\documentclass[letterpaper]{article} 
\usepackage{aaai2027}  
\usepackage[hyphens]{url}  
\usepackage{graphicx} 
\usepackage{natbib}  
\usepackage{caption} 
\usepackage{algorithm}
\usepackage{algorithmic}

\usepackage{newfloat}
\usepackage{listings}
\DeclareCaptionStyle{ruled}{labelfont=normalfont,labelsep=colon,strut=off} 
\floatstyle{ruled}
\newfloat{listing}{tb}{lst}{}
\floatname{listing}{Listing}

\usepackage{booktabs}
\usepackage{xcolor}
\usepackage{soul}
\sethlcolor{yellow}
\usepackage{enumitem}
\usepackage{amssymb}
\usepackage{algorithm}
\usepackage{algorithmic}
\usepackage{amsmath}
\usepackage[capitalize,noabbrev]{cleveref}
\usepackage{tikz}
\usetikzlibrary{arrows.meta}
\usepackage{mathtools}
\usepackage{multirow}
\usepackage{tabularx}
\usepackage{amsthm}
\newtheorem{proposition}{Proposition}
\usepackage{booktabs} 
\usepackage[table]{xcolor} 

\usepackage{threeparttable}
\usepackage{bm}

\definecolor{rankgold}{RGB}{255, 215, 80}
\definecolor{ranksilver}{RGB}{205, 210, 215}
\definecolor{rankbronze}{RGB}{225, 160, 95}
\newcommand{\rankbadge}[2]{%
  \tikz[baseline=(n.base)]{
    \node[
      circle,
      draw=black,
      line width=0.12pt,
      fill=#1,
      inner sep=0.35pt,
      minimum size=6.5pt
    ] (n) {\tiny\textbf{#2}};
  }%
}

\newcommand{\rankmark}[2]{%
  \mathllap{\rankbadge{#1}{#2}\hspace{0.1em}}%
}

\newcommand{\best}[1]{%
  \rankmark{rankgold}{1}\mathbf{#1}%
}

\newcommand{\second}[1]{%
  \rankmark{ranksilver}{2}\mathbf{#1}%
}

\newcommand{\third}[1]{%
  \rankmark{rankbronze}{3}\mathbf{#1}%
}

\newcommand{\norank}[1]{#1}
\newcommand{\pms}[1]{\scalebox{0.75}{$\pm$ #1}}

\newcommand{\lightmidrule}{%
  
    \arrayrulecolor{gray!60}%
    \specialrule{0.3pt}{1pt}{1pt}%
    \arrayrulecolor{black}%
  
}

\newcommand{\dcell}[1]{\cellcolor{blue!9}$#1$}

\newcommand{\acell}[1]{\cellcolor{blue!18}{\boldmath$#1$}}

\definecolor{ourrow}{HTML}{E4ECF8}

\newcommand{\oursrow}{\rowcolor{blue!10}}

\newcommand{\plotpanel}[3]{%
  \IfFileExists{#1}{%
    \includegraphics[width=\linewidth,height=#2,keepaspectratio]{#1}%
  }{%
    \fbox{\parbox[c][#2][c]{0.92\linewidth}{\centering\scriptsize
      Missing image\\[2pt]\texttt{\detokenize{#1}}\\[2pt]#3}}%
  }%
}

\title{Channel-Partitioned Neural Models for\\ Irregular Multivariate Time Series Prediction}
\author{
    Ankitkumar Joshi,
    Milos Hauskrecht
}
\affiliations{
    Department of Computer Science, University of Pittsburgh\\
    Pittsburgh, PA 15260, USA\\
    \{ahjoshi, milos\}@pitt.edu
}

\begin{document}

\maketitle

\begin{abstract}
Forecasting irregularly sampled multivariate time series (ISMTS) is challenging because observations are asynchronous and sparse, and individual time series (channels) may exhibit complex temporal dynamics and interaction patterns. Hence learning accurate prediction models defined upon high dimensional ISMTS may in general require large sample sizes. This creates a fundamental challenge: how can ISMTS prediction models be learned reliably when the sample size is limited? We study this question by exploring structured ISMTS representations that explicitly model channel-specific dynamics and their interactions. Accordingly, we divide existing ISMTS prediction models into channel-shared (CS) and channel-partitioned (CP) representations and show that CP models tend to outperform CS models across multiple benchmark datasets. To show the benefits of channel partitioning, we convert four existing CS models into their CP variants. These CP variants compare favorably to their CS counterparts, showing their sample efficiency benefits. They are also close to or better than existing state-of-the-art CP models.  We explore two versions of CP models: CPI and CPNI that refer to models with and without cross-channel interactions.
We show the CPI models improve the MSE only by 8\% on average across our clinical benchmarks, indicating that cross-channel information remains useful but its impact is modest compared to CPNI models for these benchmarks. 
Because cross-channel interactions scale quadratically with the number of channels in CPI models, learning them all from limited data is costly. We therefore introduce a lagged cross-correlation heuristic that ranks interactions and selects a reliable subset of channel pairs using the training data, reducing interaction complexity and further improving CPI performance on high-dimensional, sparse data.
\end{abstract}


\section{Introduction}
Irregularly sampled multivariate time series (ISMTS) arise in many real-world data-acquisition settings where observations are recorded at non-uniform times and different observation sequences that form multivariate time series (also called channels) are not necessarily observed simultaneously. 
The observation sequences often correspond to distinct underlying processes operating at different temporal scales and with different measurement characteristics. For example patient's physiological signals such as heart rate and arterial blood pressure may change in minutes, whereas laboratory measurements like hemoglobin or creatinine typically evolve over much longer time horizons. In addition, channels are often sampled at substantially different rates, ranging from continuously monitored vital signs to intermittently ordered laboratory tests, and may originate from heterogeneous sensors or clinical systems with different noise levels, latencies, calibration errors, and failure modes.
\begin{figure}
    \centering
    \includegraphics[width=0.87\linewidth]{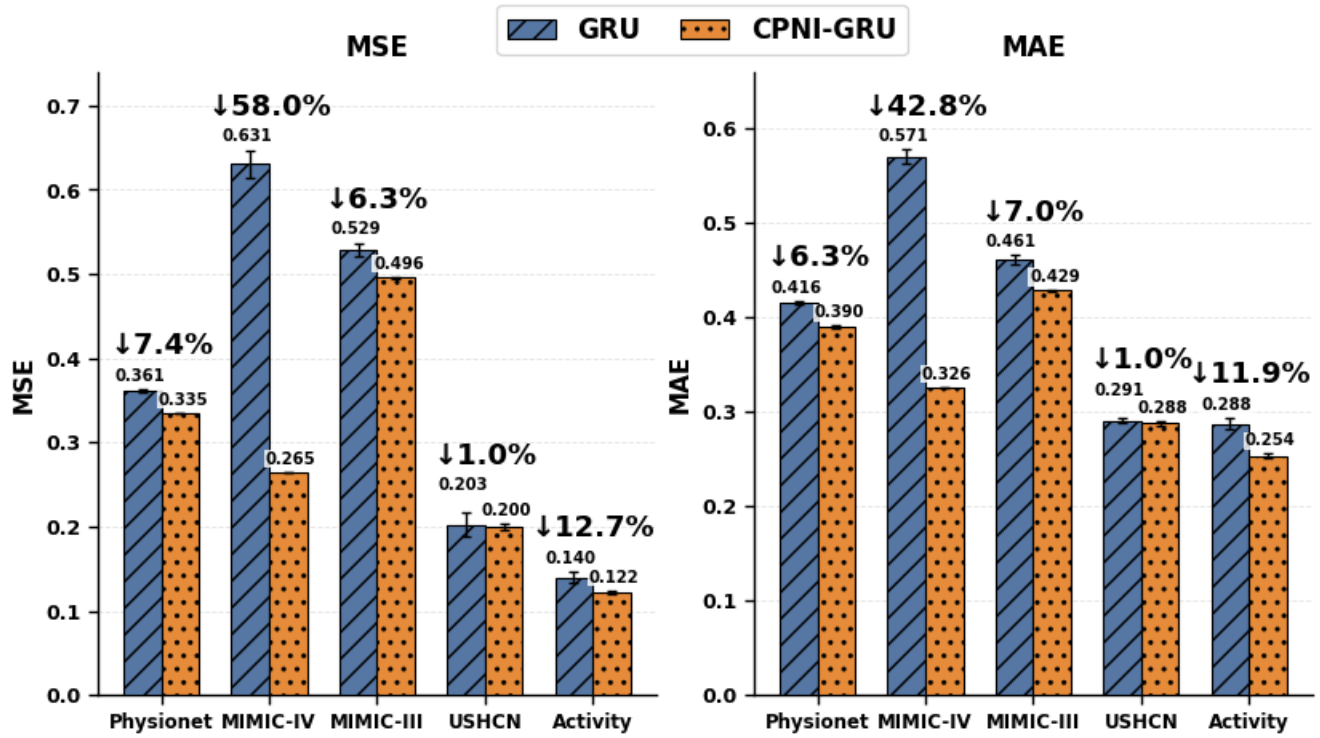}
    \caption{Comparing Unrestricted and Channel-Partitioned GRU models on five ISMTS benchmarks.}
    \label{fig:intro_gru_cpni_gru}
    \vspace{-2.0em}
\end{figure}
Despite this heterogeneity, meaningful cross-channel temporal dependencies may exist. For instance, heart rate may increase when blood pressure is low, or when the body temperature is high.  Capturing such patterns requires models to jointly reason about irregular timing, uneven sampling density, and cross-channel interactions. However, in practice, available multivariate trajectories are often limited in length and number, making it challenging to reliably learn these complex dependencies. All of the above 
create a fundamental sample-efficiency challenge for ISMTS models, motivating the need for representations and architectures that can generalize effectively from limited data.

The focus of this work is on the development and exploration of structured channel-partitioned representations with the aim of improving sample efficiency of ISMTS predictive model learning especially in cases where the number of samples is limited. The channel partitioned representation refers to ISMTS representations that build upon explicit representations of individual (univariate) time series. These individual representations may or may not be later combined to improve the predictions. The structural assumptions embedded in models we aim to learn often provide natural mechanism for controlling their complexity and learning efficiency. To illustrate this in context of ISMTS and channel partitioning,
we have conducted a comparison between a GRU model \cite{GRUPaper} adapted for ISMTS prediction and a parameter-matched, channel-partitioned variant that does not permit cross-channel interactions (referred to as CPNI-GRU later in the paper). We evaluate both models under identical training settings on five widely used ISMTS benchmark datasets. The results show channel-independent version of the model CPNI-GRU improves both MSE and MAE across all benchmarks, reducing MSE by up to 58.0\% and MAE by up to 42.8\% respectively. These consistent gains suggest that the sample size of five ISMTS benchmark datasets is insufficient to properly estimate parameters of the unrestricted prediction model and that additional structural restrictions placed on the model can outperform it. These observations motivate the focus of our work: understanding how channel-partitioned ISMTS representations and their extensions may shape the sample efficiency of ISMTS prediction models. 
 
We review the existing methods in more detail in the related work section and divide them into models based on channel-shared (CS) and channel-partitioned (CP) representations. In the experiment section, we show that CP models tend to outperform CS models on multiple real-world ISMTS benchmarks. The channel partitioning principle may be applied also to the development of new sample efficient predictive models. To demonstrate this, we take four existing channel-shared temporal models: GRU, GRUwE, CouplingFlow and mTAND, and show how one can convert their temporal representations to channel partitioned models, and then show how one can incorporate channel interactions into these models. Finally, since the number of all possible cross-channel interactions is quadratic in the number of channels, we show how one can further restrict interactions to a smaller subset. Through comprehensive experiments we show that all these steps can improve the quality of the new predictive models when compared to their channel-shared versions. 

\noindent Primary contributions of our work are:

\begin{itemize}[leftmargin=1.em,itemsep=0.3em,topsep=0pt,parsep=0.1pt,partopsep=0pt]
    \item We formalize channel representation as a model-design axis in ISMTS models, introducing Channel-Shared (CS), Channel-Partitioned with No Interactions (CPNI), and Channel-Partitioned with Interactions (CPI) classes.

    \item Our benchmarks show that the strongest ISMTS models use CPI representations. Stricter CPNI models consistently outperform CS equivalents: for five benchmarks and four temporal modeling mechanisms, every parameter-matched CPNI variant reduces both MSE and MAE and is more sample-efficient, often matching or exceeding CS performance using only a fraction of the training data.

    \item To quantify the benefit of cross-channel information for CPI models, we introduce a channel-shuffling probe that preserves each channel's observation sequence while removing its alignment with other channels. Briefly, by retraining the CPI model on shuffled data and comparing it to the model trained on the original (aligned) data we can measure the benefit of channel interactions. Applying the approach across our benchmark data,  we observe cross-channel modeling improvements of 8\% on average. 
    This shows the cross-channel information is useful but of modest benefit compared to CPNI models across our benchmark data. 

    \item We introduce Channel-Partitioned with Selective Interactions (CPSI), that relies on lagged cross-correlation heuristic to restrict cross-channel interactions to a subset of channel pairs, reducing interaction complexity and consistently improving representative CPI models on high-dimensional, sparse data.
\end{itemize}

\section{Related Work}
\noindent\textbf{Existing Approaches by Temporal Representation.}
Multivariate irregular time series prediction has been studied through several architectural paradigms, including recurrent models \cite{GRUDPaper,GRUwE} that use temporal decay mechanisms to account for elapsed time between observations and prediction points; neural differential equation models \cite{CRUPaper,LatentODEPaper,NeuralCDEPaper,GRUODEBayes}; attention- and Transformer-based models \cite{mTANDPaper,TransformerHawkes,SAHP,timeCHEAT,CVTA}; patching-based models \cite{APN,TPGNN}; multi-scale and frequency-domain models \cite{ReIMTS,TFMixer}; and graph neural network models \cite{Raindrop,grafitiPaper,HyperIMTS,TPGNN}. While designing expressive mechanisms for temporal dynamics is important, this perspective does not fully capture how models organize information across channels. In particular, models with similar temporal representations may make different choices about channel structure: APN \cite{APN} and t-PatchGNN \cite{TPGNN} both use patch-based temporal representations, but APN builds channel-specific summaries independently, whereas t-PatchGNN applies graph message passing across channels and temporal patches, illustrating that temporal representation alone provides a limited view of a model's design choices.\\
\noindent\textbf{Channel-Interaction Strategies.}
TimeCHEAT \cite{timeCHEAT} characterizes channel modeling in ISMTS by distinguishing channel-independent, channel-dependent, and channel-harmony strategies. However, this perspective does not explicitly distinguish how predictive representations are organized across channels, thereby grouping together models that compress all channel histories into a shared latent state and models that preserve channel-specific representations while permitting cross-channel interaction. For example, GRUwE \cite{GRUwE} and HyperIMTS \cite{HyperIMTS} are both channel-dependent under this framework, yet GRUwE predicts from a single shared latent state, whereas HyperIMTS maintains distinct channel-specific representations connected through inter-channel message passing. Our proposed channel representation classes separate this missing representational axis: it first distinguishes channel-shared from channel-partitioned models and further separates channel-partitioned models based on if they permit cross-channel interactions. Considering channel representation as a distinct model-design aspect enables controlled comparisons of how information is shared across channels while holding their temporal modeling fixed.
\section{ISMTS Channel Representation Classes}
To formalize channel representation as a distinct model-design axis, we categorize existing neural ISMTS models by the functional dependence between each channel's prediction and the channel representations:

\smallskip
\noindent
\begin{minipage}[t]{0.35\linewidth}
  \vspace{1em}
  \centering
  \includegraphics[width=\linewidth]{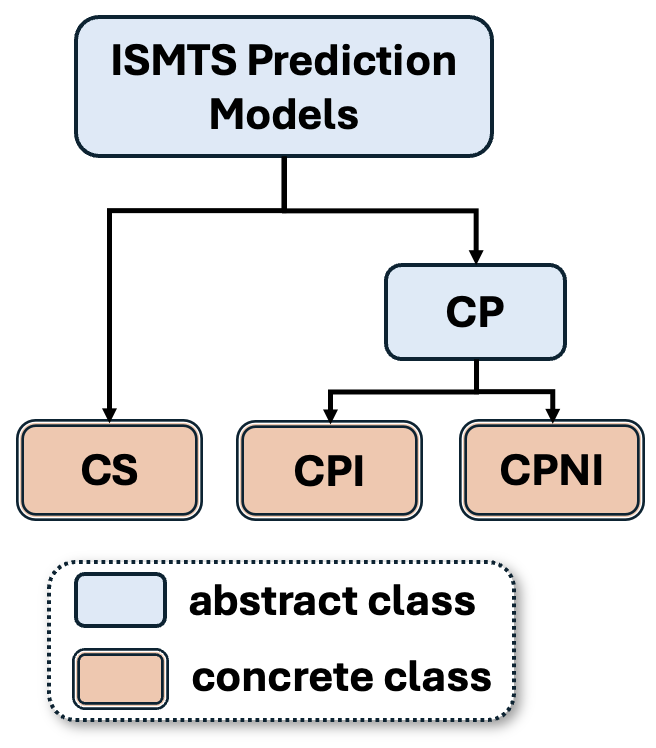}
  \captionof{figure}{\\Relationship between channel representation classes. CS and CP are disjoint; CPNI and CPI are disjoint subclasses of CP.}
  \label{fig:venn_taxonomy}
\end{minipage}\hfill
\begin{minipage}[t]{0.64\linewidth}
\raggedright
\begin{itemize}[leftmargin=1.em,itemsep=0.3em,topsep=0pt,parsep=0.1pt,partopsep=0pt]
    \item \textbf{Channel-Shared (CS):} prediction for channel $c$ depends on a shared latent representation built from the histories of all channels, \textit{without} maintaining a distinct channel-specific latent representation.
    \item \textbf{Channel-Partitioned with No Interactions (CPNI):} prediction for channel $c$ depends on a channel-specific representation built \textit{only} from the past observations of channel $c$.
    \item \textbf{Channel-Partitioned with Interactions (CPI):} prediction for channel $c$ depends on a channel-specific latent representation, while also permitting cross-channel interactions.
\end{itemize}
\end{minipage}
\smallskip

\begin{table}[t]
    \centering
    \scriptsize
    \setlength{\tabcolsep}{4pt}

    \begin{tabularx}{\columnwidth}{
        @{}l >{\raggedright\arraybackslash}X@{}
    }
        \toprule
        \textbf{Class} &
        \textbf{Representative Neural ISMTS Models} \\
        \midrule

        \textbf{CS} &
        GRU \cite{GRUPaper},
        LSTM \cite{LSTMPaper},
        GRU-D \cite{GRUDPaper},
        GRUwE \cite{GRUwE},
        Latent ODE \cite{LatentODEPaper},
        GRU-ODE-Bayes \cite{GRUODEBayes},
        CRU \cite{CRUPaper},
        Neural CDE \cite{NeuralCDEPaper},
        mTAND \cite{mTANDPaper},
        SeFT \cite{SeFT}, and
        CouplingFlow \cite{NeuralFlows}.
        \\

        \addlinespace[0.35em]

        \textbf{CPNI} &
        APN \cite{APN}.
        \\

        \addlinespace[0.35em]

        \textbf{CPI} &
        PrimeNet \cite{PrimeNet},
        GNeuralFlows \cite{GNeuralFlows},
        Warpformer \cite{Warpformer},
        Raindrop \cite{Raindrop},
        GraFITi \cite{grafitiPaper},
        t-PatchGNN \cite{TPGNN},
        HyperIMTS \cite{HyperIMTS}, 
        ReIMTS \cite{ReIMTS},
        TFMixer \cite{TFMixer},
        CVTA \cite{CVTA},
        and
        TimeCHEAT \cite{timeCHEAT}.
        \\

        \bottomrule
    \end{tabularx}

    \caption{Representative neural ISMTS models organized by the proposed channel representation classes.}
    \label{tab:taxonomy}
\end{table}

\noindent Mapping representative models onto the proposed channel representation classes in Table~\ref{tab:taxonomy}, shows that existing ISMTS models largely concentrate in two model designs: they either collapse all channels into a shared latent state (CS) or maintain channel-specific representations and permit interactions (CPI). Interestingly, among the surveyed methods, APN is the only model in the interaction-free CPNI class. 
\cref{fig:venn_taxonomy} summarizes the relationships between the channel representation classes.

\section{Problem Setup}

In this work, we consider ISMTS prediction problem for $C>1$ distinct channels.
For each sample, the observed history is represented as a collection of 
channel-specific irregular sequences:
\[
\mathcal{X} = \{\mathcal{X}_c\}_{c=1}^{C}, 
\qquad 
\mathcal{X}_c = \{(t^i_c, x^i_c)\}_{i=1}^{L_c},
\]
where, $t^i_c \in \mathbb{R}_{\geq 0}$ denotes the timestamp of the $i$-th 
observation for channel $c$, $x^i_c \in \mathbb{R}$ is the corresponding value, 
and $L_c$ is the number of observations available for that channel. The 
timestamps are irregular and asynchronous: different channels may have 
different numbers of observations, and observations across channels need not 
occur at the same time. Given the observed history $\mathcal{X}$, the goal is to predict values at a 
set of future time points $\{t^j_c\}_{j=1}^{T_c}$ for all channels with valid targets, where each query time occurs after the last observed timestamp for 
that channel, i.e., $t^j_c > t^{L_c}_c, \forall j \in \{1,\ldots,T_c\}$. The corresponding target values are:
\[
\mathcal{Y} = \{\mathcal{Y}_c\}_{c=1}^{C},
\qquad
\mathcal{Y}_c = \{(t_c^j, y^j_c)\}_{j=1}^{T_c}.
\]
A prediction model $f_{\theta}$ maps the irregular history and query set to predicted values and is trained using a supervised objective such as:
\[
\hat{y}^j_c = f_{\theta}(\mathcal{X},t^j_c),
\qquad
\mathcal{L}_{}(\theta)
=
\frac{1}{\sum_{c=1}^{C} T_c}
\sum_{c=1}^{C}
\sum_{j=1}^{T_c}
\ell(\hat{y}^j_c, y^j_c),
\]
where $\ell$ is typically squared-error loss. We report and compare prediction performance using
mean squared error (MSE) and mean absolute error (MAE) at the predicted time points $t^j_c$.

\section{Channel-Partitioned Neural Models}
To isolate the effect of channel representation while keeping the temporal modeling mechanism fixed, we convert a representative set of CS models into CPNI variants. As summarized in Table~\ref{tab:between_observation_dynamics}, these CS models span increasingly expressive assumptions about continuous-time dynamics between observations: GRU assumes constant dynamics between observations, GRUwE introduces monotonic temporal decay, CouplingFlow uses learned continuous-time state evolution, and mTAND uses attention-based temporal representations to capture flexible dependencies across irregular observation times. We describe the construction of CPNI models next.
\begin{table}[t]
\centering
\scriptsize
\renewcommand{\arraystretch}{1.15}
\setlength{\tabcolsep}{2pt}
\begin{tabular}{@{}l p{0.54\columnwidth} c@{}}
\toprule
\textbf{Method}
& \textbf{Continuous-Time State Evolution}
& \textbf{Temporal Dynamics} \\
\midrule
\textbf{GRU}
& $h(t)=h_{i-1}$
& Constant \\

\textbf{GRUwE}
& $h(t)=h_{i-1}\odot\gamma(t-t_{i-1})$
& Monotonic \\

\textbf{CouplingFlow}
& $h(t) = h_{i-1}+\int_{0}^{t-t_{i-1}}
   f_\theta(h(\tau),\tau)\,d\tau$
& Non-monotonic \\

\textbf{mTAND}
& $h(t)=\sum_j \alpha(t,\tau_j)v_j$
& Non-monotonic \\
\bottomrule
\end{tabular}
\caption{Representative Channel-Shared (CS) models spanning a spectrum of between-observation temporal dynamics.}
\label{tab:between_observation_dynamics}
\end{table}

\noindent\textbf{CPNI-GRU.}
We define CPNI-GRU by replacing the joint latent state with channel-specific state \(\mathbf{h}_c\). For channel \(c\), the state is constant
between observations and updated only when that channel is observed:
\[
\begin{aligned}
\mathbf{h}_c^{\,i-}
&=
\mathbf{h}_c^{\,i-1},
\qquad
\tilde{\mathbf{h}}_c^{\,i}
=
\mathrm{GRU}_c\!\left(
\mathbf{h}_c^{\,i-},\,x_c^{\,i}
\right),\\
\mathbf{h}_c^{\,i}
&=
\begin{cases}
\tilde{\mathbf{h}}_c^{\,i}, & m_c^{\,i}=1,\\
\mathbf{h}_c^{\,i-},       & m_c^{\,i}=0,
\end{cases}
\qquad
\hat y_c^{\,j}
=
g_c\!\left(\mathbf{h}_c^{\,j-}\right).
\end{aligned}
\]
Here, \(x_c^{\,i}\), \(m_c^{\,i}\in\{0,1\}\), and \(\mathbf{h}_c^{\,i-} \in \mathbb{R}^D\) denote, respectively, the value of channel \(c\), its observation indicator mask, and its latent state immediately before time step \(i\). At future prediction step \(j\), the channel-specific prediction head \(g_c\) maps the query state \(\mathbf{h}_c^{\,j-}\) to the forecast \(\hat y_c^{\,j}\). Because neither \(\mathrm{GRU}_c\) nor \(g_c\) receives observations or interact with states from any other channels, each forecast depends exclusively on channel \(c\)'s observed history, enforcing the CPNI constraint by construction.

\begin{figure}
    \centering
    \includegraphics[width=0.97\linewidth]{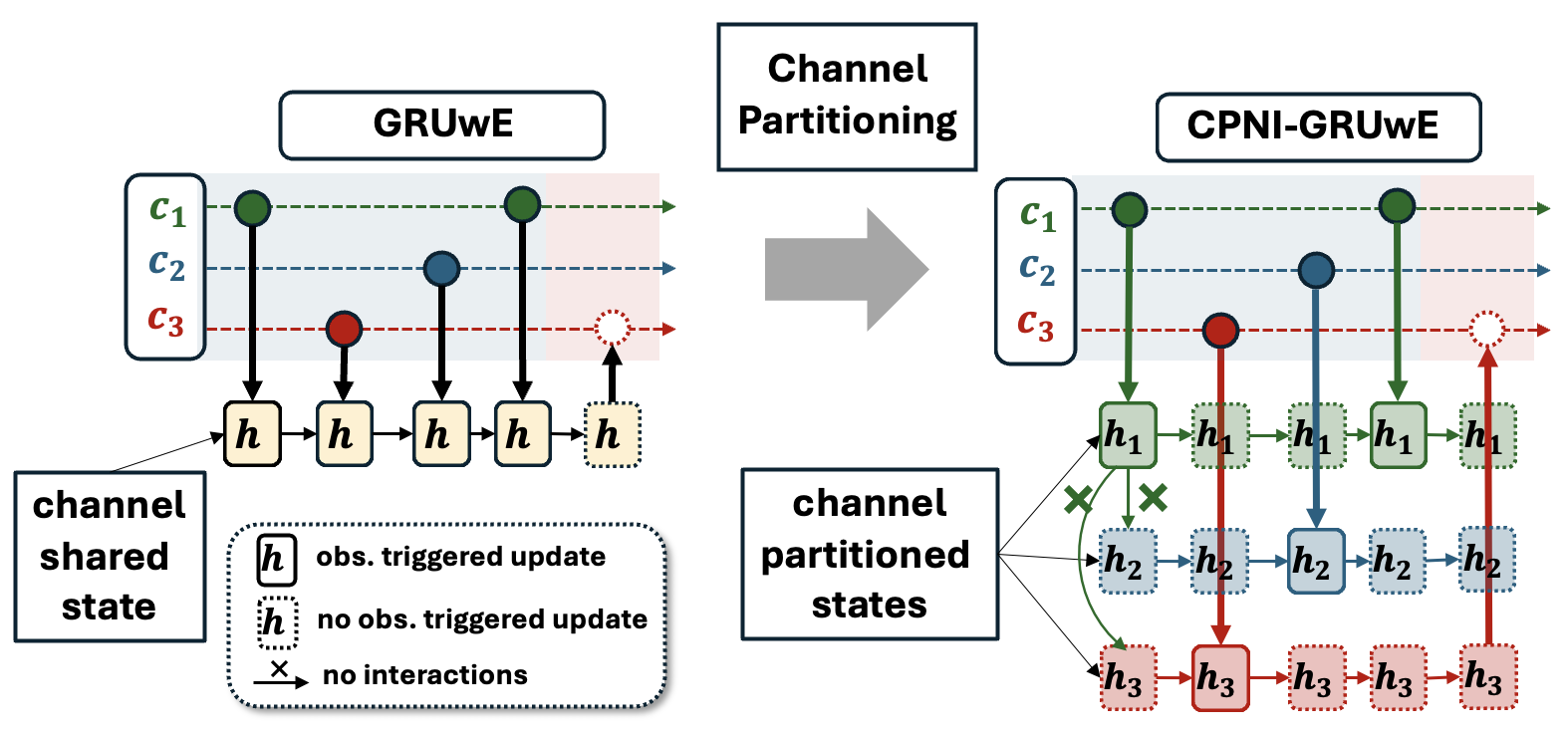}
    \caption{Illustration of the channel-partitioning transformation applied to GRUwE model. For GRUwE, a shared recurrent state is replaced with independently updated channel-specific hidden states.}
    \label{fig:cpni_gruwe}
\end{figure}

\noindent\textbf{CPNI-GRUwE.}
GRUwE extends GRU by applying learnable elapsed-time dynamics between observations. As shown in \cref{fig:cpni_gruwe}, we obtain CPNI-GRUwE by replacing the shared latent state with channel-specific states \(\mathbf{h}_c\), while preserving the GRUwE update independently
within each channel:
\[
\begin{aligned}
\mathbf{h}_c^{\,i-}
&=
\mathbf{h}_c^{\,i-1}\odot
\gamma_c\!\left(t^{i}-t^{i-1}\right),\\
\tilde{\mathbf{h}}_c^{\,i}
&=
\mathrm{GRUwE}_c\!\left(
\mathbf{h}_c^{\,i-},\,x_c^{\,i},\,m_c^{\,i}
\right),\\
\mathbf{h}_c^{\,i}
&=
\begin{cases}
\tilde{\mathbf{h}}_c^{\,i}, & m_c^{\,i}=1,\\
\mathbf{h}_c^{\,i-},       & m_c^{\,i}=0,
\end{cases}
\qquad
\hat y_c^{\,j}
=
g_c\!\left(\mathbf{h}_c^{\,j-}\right).
\end{aligned}
\]
\noindent Here, \(\gamma_c\) learns the channel-specific exponential decay, while \(\mathrm{GRUwE}_c\) performs the corresponding observation-triggered state reset. Because its states, dynamics, updates, and prediction heads are all channel-specific and do not permit information exchange between channel states, it belongs to the CPNI class.

\begin{figure}[t]
    \centering
    \includegraphics[width=0.97\linewidth]{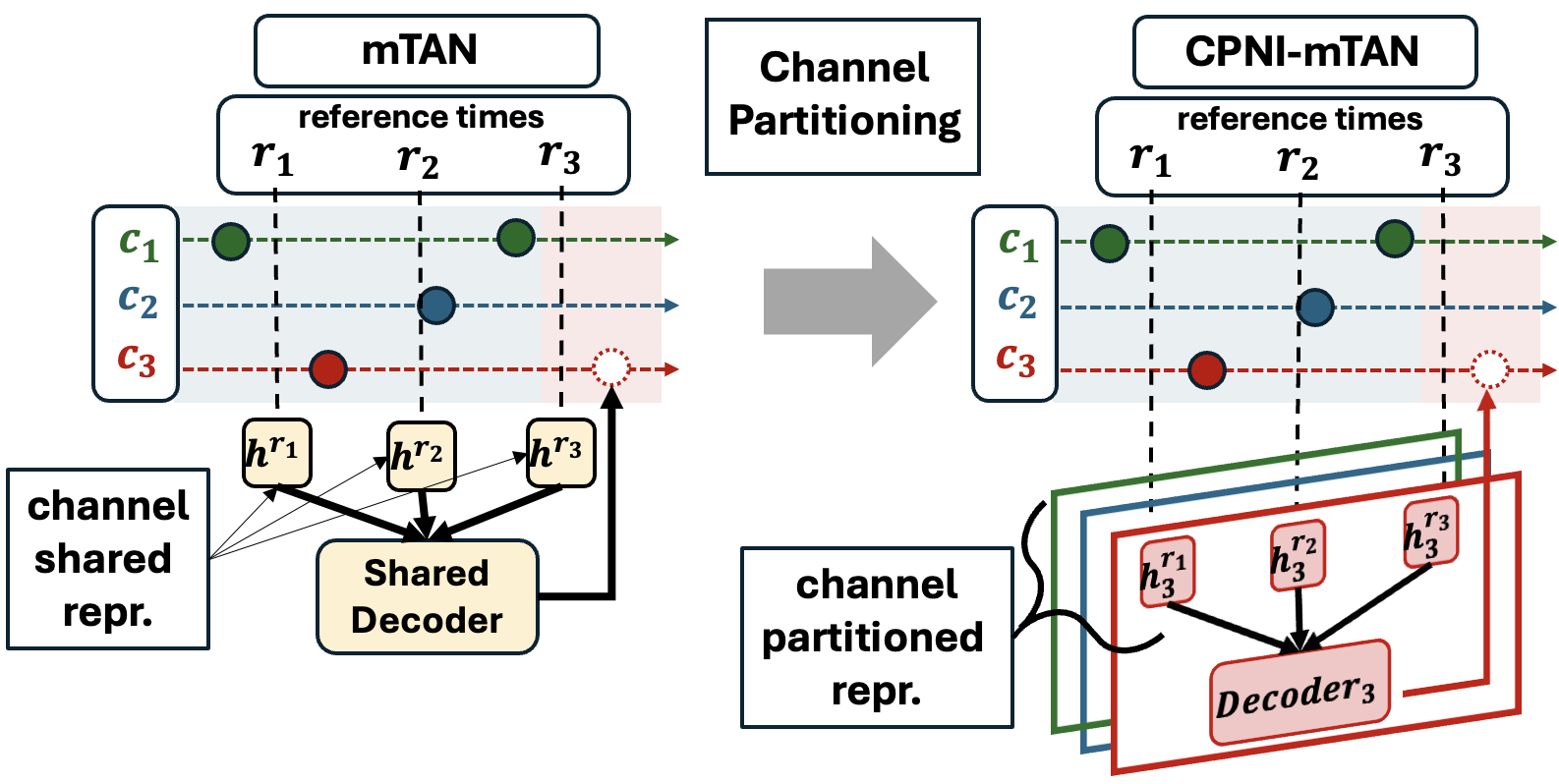}
    \caption{
    Illustration of channel partitioning in mTAND. mTAND constructs shared reference-time representations and decodes them jointly, whereas CPNI-mTAND learns channel-specific reference-time representations with an independent decoder for each channel.
    }
    \label{fig:cpni_mtand}
\end{figure}

\noindent\textbf{CPNI-CouplingFlow.}
Extending GRU observation model to more expressive inter-observation dynamics, affine coupling flows capture flexible, non-monotonic temporal behavior. In CPNI-CouplingFlow, each channel has its own affine coupling flow, GRU update, and prediction head. For the \(i\)-th observation of channel \(c\), the hidden state is first evolved by the channel's coupling flow and then updated by its GRU:
\[
\begin{aligned}
\mathbf{h}_c^{\,i-}
&=
\mathrm{CouplingFlow}_c\!\left(
\mathbf{h}_c^{i-1}, \,
t_c^i-t_c^{i-1}
\right),\\
\tilde{\mathbf{h}}_c^{\,i}
&=
\mathrm{GRU}_c\!\left(
\mathbf{h}_c^{\,i-}, \,x_c^{\,i}
\right),\\
\mathbf{h}_c^{\,i}
&=
\begin{cases}
\tilde{\mathbf{h}}_c^{\,i}, & m_c^{\,i}=1,\\
\mathbf{h}_c^{\,i-},       & m_c^{\,i}=0,
\end{cases}
\qquad
\hat y_c^{\,j}
=
g_c\!\left(\mathbf{h}_c^{\,j-}\right).
\end{aligned}
\]

\noindent This is a CPNI model because each prediction is computed exclusively from the corresponding channel's observed history, with no cross-channel information mixing.

\noindent\textbf{CPNI-mTAND.}
mTAND is a variational autoencoder with an encoder–decoder architecture: an encoder maps irregular observations to a distribution over latent trajectories on a reference time points $\{r_q\}_{q=1}^R$, and a decoder generates forecast values at query time points. As illustrated in \cref{fig:cpni_mtand}, CPNI-mTAND factorizes this pipeline by channel, using an independent encoder, sampled latent trajectory, and a decoder for each channel:
\[
\begin{aligned}
\left(\bm{\mu}_c,\log \bm{\sigma}_c^2\right)
&=
\mathrm{Encoder}_c
\left(
\mathcal X_c,\{r_q\}_{q=1}^R
\right),\\
\mathbf{h}_c
&=
\bm{\mu}_c+\bm{\sigma}_c\odot\bm{\epsilon}_c,
\qquad
\bm{\epsilon}_c\sim\mathcal N(0,I),\\
\hat y_c^{\,j}
&=
\mathrm{Decoder}_c
\left(
\mathbf{h}_c,t_c^j
\right).
\end{aligned}
\]
\noindent Because these operations are performed independently for each channel and channel representations do not interact, every forecast depends exclusively on the corresponding channel's observed history, thereby satisfying the CPNI constraint.

\subsection{Channel-Partitioned with Interaction}
\label{interaction_model}
To obtain Channel-Partitioned with Interactions (CPI) we augment each CPNI model with a latent interaction layer.
The CPNI models first processes each channel history $\mathcal{X}_c$ independently, producing channel-specific states $\mathbf{h}_c^{\,i}$ at valid observations and query states $\mathbf{h}_c^{\,j-}$ at future query times $t_c^j$. We collect these channel--time representations as:
\[
\begin{aligned}
\mathcal{H}
&=
\{\mathbf{h}_c^{\,i}:m_c^{\,i}=1\}_{c,i}
\cup
\{\mathbf{h}_c^{\,j-}\}_{c,j},
\\
\bar{\mathcal{H}}
&=
\operatorname{ReLU}\!\left(
\mathcal{H}
+
\operatorname{MHA}(\mathcal{H};\mathbf{M})
\right),
\qquad
\hat y_c^{\,j}
=
g_c\!\left( \bar{\mathbf{h}}_c^{\,j-}\right).
\end{aligned}
\]
where, $\mathbf{M}$ masks invalid tokens (i.e., $\{h_c^i : m_c^i = 0\}$) that determines which channel pairs may interact and $\operatorname{MHA}$ denotes standard multi-head attention operation. By default, CPI permits dense interactions between every pair of valid channel--time representations. 
In summary, latent representation $\mathbf{h}_c^{j-}$ are constructed only from channel-specific observations and $\bar{\mathbf{h}}_c^{j-}$ that is used to drive downstream prediction, incorporates cross-channel interactions. In our experiments, we implement CPI counterparts for the following CPNI models: GRU, GRUwE and CouplingFlow along with GraFITi.\footnote{GraFITi is a CPI model but, it restricts cross-channel interactions to channel nodes with simultaneous observations.}

\subsection{Channel-Partitioned with Selective Interactions}
Our prediction benchmark and channel-shuffling probe confirm that CPI models benefit from modeling cross-channel interactions. However, when data are limited, high-dimensional, and sparse, permitting all $C(C-1)$ directed interactions may introduce spurious cross-channel dependencies. Using Channel-Partitioned with Selective Interactions (CPSI) models, we analyze if reducing the cross-channel interaction complexity in CPI models improves the generalization. Concretely, CPSI models operate in two phases: (i) extracting a binary interaction mask $\textbf{A}\in\{0,1\}^{C\times C}$ that encodes the selected channel pairs from the training sequences, and (ii) imposing the mask during cross-channel attention operation(s) in the CPI models.\\
\noindent\textbf{Extracting the interaction mask.} From the training split, we score each ordered channel pair by its time-lagged cross-correlation \cite{CFMethodComparison}, capturing directed lead–lag associations such as a drop in blood pressure preceding a rise in vasopressor dosing. To avoid admitting spurious pairs from sparsely-observed pairs, we retain an interaction only when a bootstrap lower bound \cite{tibshirani1993introduction} on its score exceeds a fixed threshold, yielding a reliability-controlled binary mask. The mask is thus computed using a fast, linear screen, yet because it only gates which pairs interact, the backbone remains free to model nonlinear dependence among the selected channels. Full procedural details (lag binning, sample-size weighting, and confidence intervals) are included in the Appendix.

\noindent\textbf{Imposing selective interactions.} We form the CPSI variant of any CPI model by masking its cross-channel attention with the interaction mask extracted above, so each channel attends only to its retained source channels. We convert top-three existing CPI models including GraFITi, Warpformer, and HyperIMTS, and our CPI-GRUwE and CPI-CouplingFlow to their CPSI equivalents this way. It is important to note that the interaction mask constrains each attention step directly, but does not isolate channels in a strict sense: in stacked architectures, pruned pairs can still interact indirectly in downstream layers.

\section{Empirical Results and Discussion}
To determine how channel representations influence ISMTS prediction, we investigate five questions: \textit{Does channel representation affect forecasting accuracy?} (\textbf{Prediction Benchmark}); \textit{Do the benefits of partitioning generalize across temporal architectures, and do CPI models benefit from cross-channel interactions?} (\textbf{CS--CPNI} and \textbf{CPNI--CPI Comparisons}); \textit{Do selective interactions improve CPI models?} (\textbf{CPI--CPSI Comparison}); \textit{Are CPNI models sample-efficient?} (\textbf{Sample Efficiency}); and \textit{How much do CPI models rely on cross-channel information?} (\textbf{Cross-Channel Interactions}).

\begin{figure*}[t]
\centering
\begin{minipage}[t]{0.60\textwidth}
\vspace{0pt}
\centering
\scriptsize
\setlength{\tabcolsep}{6pt}
\renewcommand{\arraystretch}{1.1}

\resizebox{\linewidth}{!}{%
\begin{tabular}{lccccc}
\toprule
\textbf{Model}
& \textbf{Physionet}
& \textbf{MIMIC-IV}
& \textbf{MIMIC-III}
& \textbf{USHCN}
& \textbf{Activity} \\
\midrule

\rowcolor{gray!12}\multicolumn{6}{l}{\textit{\textbf{Channel-Shared (CS)}}} \\

\textbf{GRU}
& $0.3614\pms{0.0023}$
& $0.6312\pms{0.0162}$
& $0.5293\pms{0.0079}$
& $0.2025\pms{0.0144}$
& $0.1399\pms{0.0064}$ \\

\textbf{SeFT}
& $\norank{0.7777}\pms{0.0003}$
& $\norank{0.6713}\pms{0.0002}$
& $\norank{0.9916}\pms{0.0001}$
& $\norank{0.4097}\pms{0.0003}$
& $\norank{1.4141}\pms{0.0023}$ \\

\textbf{mTAND}
& $\norank{0.3739}\pms{0.0031}$
& $\norank{0.5124}\pms{0.0204}$
& $\norank{0.8988}\pms{0.0289}$
& $\norank{0.4946}\pms{0.0674}$
& $\norank{0.0793}\pms{0.0064}$ \\

\textbf{CouplingFlow}
& $\norank{0.4196}\pms{0.0016}$
& $\norank{0.4737}\pms{0.0018}$
& $\norank{0.7167}\pms{0.0025}$
& $\norank{0.4168}\pms{0.0429}$
& $\norank{0.1680}\pms{0.0033}$ \\

\textbf{CRU}
& $\norank{0.6189}\pms{0.0012}$
& $\norank{0.4346}\pms{0.0022}$
& $\norank{0.7065}\pms{0.0028}$
& $\norank{0.2255}\pms{0.0086}$
& $\norank{0.1374}\pms{0.0040}$ \\

\textbf{GRU-D}
& $\norank{0.3462}\pms{0.0004}$
& $\norank{0.6622}\pms{0.0018}$
& $\norank{0.5170}\pms{0.0117}$
& $\norank{0.2677}\pms{0.0212}$
& $\norank{0.1761}\pms{0.0228}$ \\

\textbf{GRUwE}
& $\norank{0.3265}\pms{0.0025}$
& $\norank{0.3031}\pms{0.0171}$
& $\norank{0.4902}\pms{0.0014}$
& $\norank{0.1970}\pms{0.0058}$
& $\norank{0.0578}\pms{0.0020}$ \\

\midrule
\rowcolor{gray!12}\multicolumn{6}{l}{%
  \textit{\textbf{Channel-Partitioned with No Interactions (CPNI)}}
} \\

\textbf{APN}
& $\norank{0.3127}\pms{0.0006}$
& $\third{0.2417}\pms{0.0018}$
& $\third{0.4763}\pms{0.0046}$
& $\norank{0.2015}\pms{0.0260}$
& $\third{0.0442}\pms{0.0006}$ \\

\oursrow\textbf{CPNI-GRU}
& $\norank{0.3346}\pms{0.0005}$
& $\norank{0.2651}\pms{0.0001}$
& $\norank{0.4959}\pms{0.0011}$
& $\norank{0.2004}\pms{0.0039}$
& $\norank{0.1221}\pms{0.0023}$ \\

\oursrow\textbf{CPNI-mTAND}
& $\norank{0.3212}\pms{0.0010}$
& $\norank{0.2984}\pms{0.0043}$
& $\norank{0.6188}\pms{0.0354}$
& $\norank{0.4538}\pms{0.0550}$
& $\norank{0.0455}\pms{0.0005}$ \\

\oursrow\textbf{CPNI-CouplingFlow}
& $\norank{0.3067}\pms{0.0004}$
& $\norank{0.2392}\pms{0.0019}$
& $\norank{0.4561}\pms{0.0013}$
& $\norank{0.1928}\pms{0.0086}$
& $\norank{0.0428}\pms{0.0002}$ \\

\oursrow\textbf{CPNI-GRUwE}
& $\norank{0.3071}\pms{0.0006}$
& $\norank{0.2369}\pms{0.0003}$
& $\norank{0.4594}\pms{0.0031}$
& $\norank{0.1798}\pms{0.0029}$
& $\norank{0.0432}\pms{0.0004}$ \\

\midrule
\rowcolor{gray!12}\multicolumn{6}{l}{%
  \textit{\textbf{Channel-Partitioned with Interactions (CPI)}}
} \\

\textbf{PrimeNet}
& $\norank{0.8035}\pms{0.0000}$
& $\norank{0.6650}\pms{0.0000}$
& $\norank{0.9900}\pms{0.0000}$
& $\norank{0.4925}\pms{0.0012}$
& $\norank{4.3697}\pms{0.0005}$ \\

\textbf{GNeuralFlows}
& $\norank{0.3881}\pms{0.0032}$
& $\norank{0.5005}\pms{0.0021}$
& $\norank{0.6950}\pms{0.0046}$
& $\norank{0.2569}\pms{0.0430}$
& $\norank{0.1734}\pms{0.0012}$ \\

\textbf{Raindrop}
& $\norank{0.3918}\pms{0.0014}$
& $\norank{0.3413}\pms{0.0046}$
& $\norank{0.5924}\pms{0.0013}$
& $\norank{0.2131}\pms{0.0067}$
& $\norank{0.0958}\pms{0.0039}$ \\

\textbf{t-PatchGNN}
& $\norank{0.3221}\pms{0.0017}$
& $\norank{0.2744}\pms{0.0022}$
& $\norank{0.5173}\pms{0.0037}$
& $\norank{0.2010}\pms{0.0191}$
& $\norank{0.0443}\pms{0.0005}$ \\

\textbf{Warpformer}
& $\third{0.3084}\pms{0.0007}$
& $\norank{0.2742}\pms{0.0023}$
& $\norank{0.4869}\pms{0.0007}$
& $\third{0.1854}\pms{0.0065}$
& $\norank{0.0539}\pms{0.0007}$ \\

\textbf{TimeCHEAT}
& $\norank{0.3108}\pms{0.0017}$
& $\norank{0.2520}\pms{0.0043}$
& $\norank{0.4786}\pms{0.0098}$
& $\best{0.1789}\pms{0.0043}$
& $\norank{0.0718}\pms{0.0042}$ \\

\textbf{GraFITi}
& $\second{0.3060}\pms{0.0009}$
& $\second{0.2267}\pms{0.0031}$
& $\second{0.4046}\pms{0.0029}$
& $\second{0.1853}\pms{0.0024}$
& $\second{0.0418}\pms{0.0004}$ \\

\textbf{HyperIMTS}
& $\best{0.2996}\pms{0.0003}$
& $\best{0.2174}\pms{0.0009}$
& $\best{0.3961}\pms{0.0168}$
& $\norank{0.1977}\pms{0.0452}$
& $\best{0.0415}\pms{0.0003}$ \\

\oursrow\textbf{CPI-GRU}
& $\norank{0.3257}\pms{0.0008}$
& $\norank{0.2420}\pms{0.0014}$
& $\norank{0.4455}\pms{0.0036}$
& $\norank{0.1969}\pms{0.0141}$
& $\norank{0.0982}\pms{0.0076}$ \\
\oursrow\textbf{CPI-CouplingFlow}
& $\norank{0.3043}\pms{0.0005}$
& $\norank{0.2279}\pms{0.0020}$
& $\norank{0.4324}\pms{0.0073}$
& $\norank{0.1932}\pms{0.0096}$
& $\norank{0.0421}\pms{0.0004}$ \\
\oursrow\textbf{CPI-GRUwE}
& $\norank{0.3044}\pms{0.0006}$
& $\norank{0.2251}\pms{0.0025}$
& $\norank{0.4283}\pms{0.0018}$
& $\norank{0.1785}\pms{0.0060}$
& $\norank{0.0430}\pms{0.0002}$ \\
\oursrow\textbf{CPI-GraFITi}
& $\norank{0.3022}\pms{0.0014}$
& $\norank{0.2158}\pms{0.0006}$
& $\norank{0.3960}\pms{0.0022}$
& $\norank{0.1880}\pms{0.0028}$
& $\norank{0.0418}\pms{0.0001}$ \\

\bottomrule
\end{tabular}%
}

\captionof{table}{%
Forecasting MSE (lower is better) across five datasets, grouped by the
proposed channel representation taxonomy. Circular markers labeled 1/2/3
denote the first-, second-, and third-best \emph{native} (existing) methods
per dataset; ranks are computed over native methods only. {\setlength{\fboxsep}{1pt}%
\smash{\colorbox{blue!10}{\strut Shaded rows}}} are our
channel-partitioned variants (\texttt{CPNI-*}, \texttt{CPI-*}), reported for
direct comparison and excluded from ranking.}
\label{tab:main_results_by_taxonomy_mse}
\end{minipage}
\hfill
\begin{minipage}[t]{0.38\textwidth}
\vspace{0pt}
\centering

\plotpanel{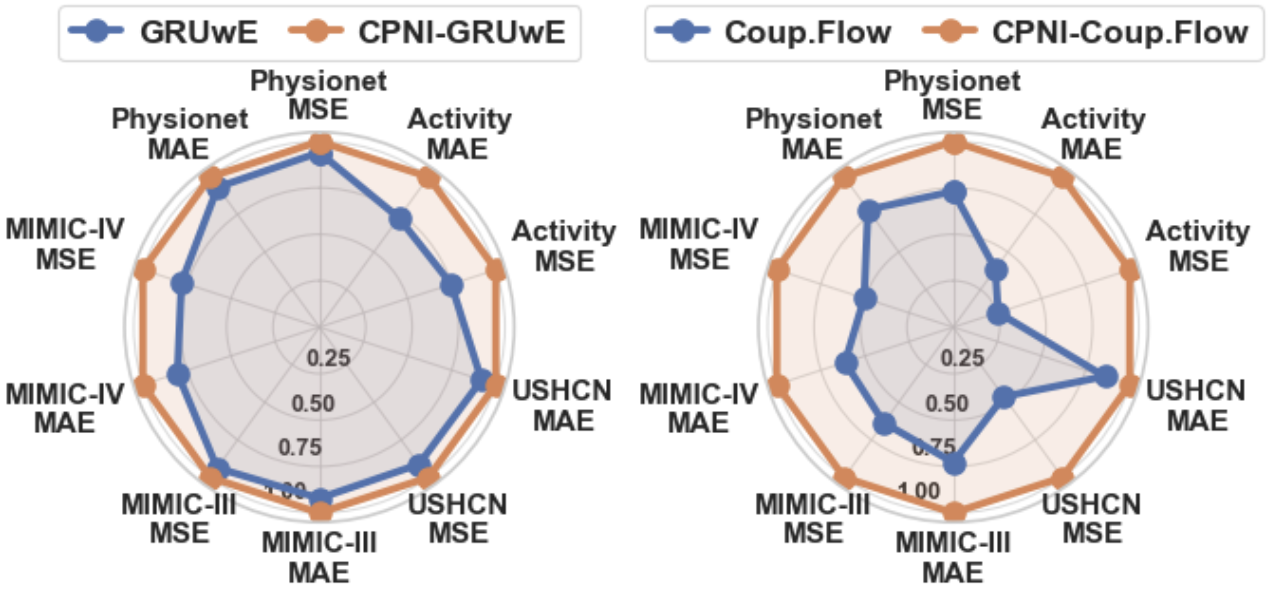}{0.15\textheight}{GRUwE / CouplingFlow radar}

\captionof{figure}{CS vs.\ CPNI for GRUwE and CouplingFlow (Coup.Flow). Each axis is a
dataset--metric pair; higher normalized scores are better.}
\label{fig:cpni_pairwise_radar}

\plotpanel{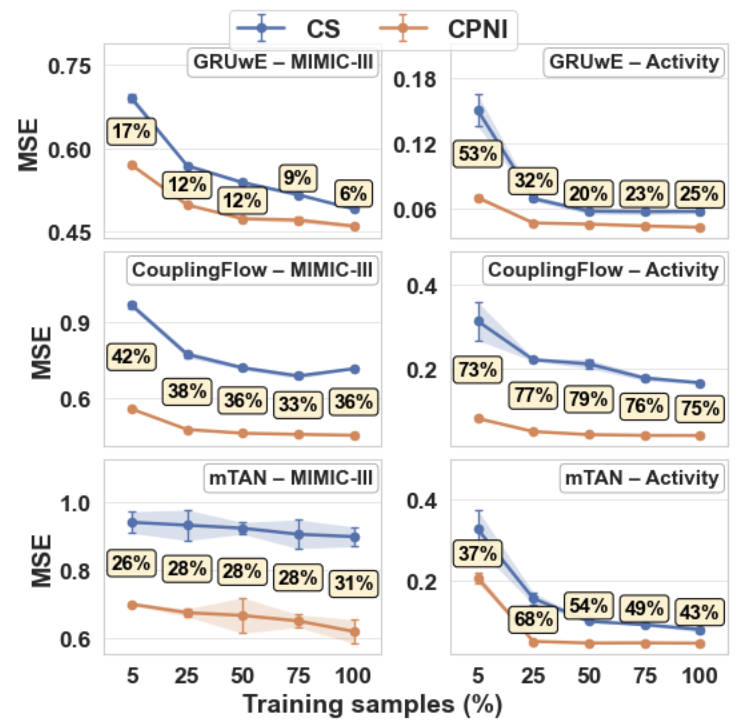}{0.40\textheight}{Activity sample efficiency}

\captionof{figure}{Test MSE vs.\ training fraction for CS (\textbf{blue}) and CPNI
(\textbf{orange}) models; boxes give
CPNI's \% MSE reduction over CS.}
\label{fig:dataset_size_activity}

\end{minipage}
\end{figure*}

\begin{table}[t]

\centering
\scriptsize
\setlength{\tabcolsep}{1.1pt}
\renewcommand{\arraystretch}{0.8}
\resizebox{\linewidth}{!}{%
\begin{tabular}{lccccc}
\toprule
\textbf{Dataset Attribute}
& \textbf{USHCN}
& \textbf{Activity}
& \textbf{Physionet}
& \textbf{MIMIC-III}
& \textbf{MIMIC-IV} \\
\midrule
\textbf{Missingness type}
& MCAR & NMAR & NMAR & NMAR & NMAR \\
\textbf{Domain}
& Climate & Wearable & Clinical & Clinical & Clinical \\
\textbf{\# Channels}
& 5 & 12 & 36 & 96 & 100 \\
\textbf{\# Samples}
& 1,114 & 1,360 & 11,981 & 21,250 & 17,874 \\
\textbf{Mean len}
& 284.8 & 120.6 & 43.9 & 25.9 & 139.1 \\
\textbf{Max len}
& 337 & 129 & 48 & 96 & 920 \\
\textbf{Interarrival variability}
& 0.99 & 0.39 & 0.16 & 1.07 & 1.56 \\
\textbf{Missingness (\%)}
& 78.0 & 75.0 & 80.5 & 94.2 & 97.8 \\
\textbf{Time resolution}
& 1d & 1ms & 1h & 30m & 1m \\
\textbf{Context time span}
& 150d & 3000ms & 36h & 36h & 36h \\
\textbf{Avg. pred. horizon}
& 3d & 300ms & 3h & 1.5h & 3m \\
\bottomrule
\end{tabular}%
}
\caption{Dataset statistics and sampling properties of the processed data.}
\label{tab:dataset_statistics}
\end{table}

\noindent \textbf{Datasets.} We evaluate prediction models on five diverse, real-world ISMTS datasets: USHCN \cite{dataset_ushcn}, Activity \cite{dataset_activity}, Physionet \cite{dataset_physionet}, MIMIC-III \cite{dataset_mimic_iii}, and MIMIC-IV \cite{dataset_mimic_iv}. \Cref{tab:dataset_statistics} summarizes their key characteristics.\\
\begin{table*}[t]
\centering
\scriptsize
\setlength{\tabcolsep}{3.2pt}
\renewcommand{\arraystretch}{1.10}

\resizebox{\textwidth}{!}{%
\begin{tabular}{l c *{3}{cc} c *{2}{cc} c}
\toprule
\multirow{2}{*}{\textbf{Class}}
& \multirow{2}{*}{\textbf{Model}}
& \multicolumn{7}{c}{\textbf{Clinical ISMTS}}
& \multicolumn{5}{c}{\textbf{Non-Clinical ISMTS}} \\
\cmidrule(lr){3-9}\cmidrule(lr){10-14}

& & \multicolumn{2}{c}{\textbf{MIMIC-III}}
& \multicolumn{2}{c}{\textbf{MIMIC-IV}}
& \multicolumn{2}{c}{\textbf{Physionet}}
& \multirow{2}{*}{\shortstack{\textbf{Avg}\\[2pt]$\Delta$MSE}}
& \multicolumn{2}{c}{\textbf{Activity}}
& \multicolumn{2}{c}{\textbf{USHCN}}
& \multirow{2}{*}{\shortstack{\textbf{Avg}\\[2pt]$\Delta$MSE}} \\
\cmidrule(lr){3-4}
\cmidrule(lr){5-6}
\cmidrule(lr){7-8}
\cmidrule(lr){10-11}
\cmidrule(lr){12-13}

& & MSE$\downarrow$ & MAE$\downarrow$
& MSE$\downarrow$ & MAE$\downarrow$
& MSE$\downarrow$ & MAE$\downarrow$
& & MSE$\downarrow$ & MAE$\downarrow$
& MSE$\downarrow$ & MAE$\downarrow$ & \\
\midrule

 \multirow{2}{*}{\textbf{CPNI}}

& \textbf{CPNI-CouplingFlow-Shuffle}
& $0.4567\pms{0.0012}$ & $0.3995\pms{0.0005}$
& $0.2381\pms{0.0017}$ & $0.2938\pms{0.0012}$
& $0.3064\pms{0.0003}$ & $0.3596\pms{0.0004}$
& --
& $0.0427\pms{0.0002}$ & $0.1191\pms{0.0007}$
& $0.1900\pms{0.0041}$ & $0.2870\pms{0.0034}$
& -- \\

& $\Delta(\%)$
& \dcell{-0.13\%} & \dcell{+0.08\%}
& \dcell{+0.46\%} & \dcell{+0.07\%}
& \dcell{+0.10\%} & \dcell{+0.17\%}
& \acell{+0.14\%}
& \dcell{+0.23\%} & \dcell{+0.17\%}
& \dcell{+1.45\%} & \dcell{+0.31\%}
& \acell{+0.84\%} \\

\midrule

\multirow{6}{*}{\textbf{CPI}}

& \textbf{CPI-GRUwE-Shuffle}
& $0.4711\pms{0.0028}$ & $0.4105\pms{0.0020}$
& $0.2527\pms{0.0008}$ & $0.3084\pms{0.0023}$
& $0.3089\pms{0.0007}$ & $0.3632\pms{0.0008}$
& --
& $0.0455\pms{0.0012}$ & $0.1310\pms{0.0051}$
& $0.1826\pms{0.0081}$ & $0.2822\pms{0.0062}$
& -- \\

& $\Delta(\%)$
& \dcell{-9.99\%} & \dcell{-7.38\%}
& \dcell{-12.26\%} & \dcell{-6.53\%}
& \dcell{-1.48\%} & \dcell{-0.78\%}
& \acell{-7.91\%}
& \dcell{-5.81\%} & \dcell{-9.53\%}
& \dcell{-2.30\%} & \dcell{-0.18\%}
& \acell{-4.06\%} \\

\cmidrule(lr){2-14}

& \textbf{GraFITi-Shuffle}
& $0.4466\pms{0.0067}$ & $0.3958\pms{0.0033}$
& $0.2365\pms{0.0011}$ & $0.2956\pms{0.0020}$
& $0.3046\pms{0.0014}$ & $0.3609\pms{0.0035}$
& --
& $0.0422\pms{0.0001}$ & $0.1175\pms{0.0005}$
& $0.1842\pms{0.0048}$ & $0.2823\pms{0.0140}$
& -- \\

& $\Delta(\%)$
& \dcell{-10.38\%} & \dcell{-5.97\%}
& \dcell{-4.32\%} & \dcell{-4.01\%}
& \dcell{+0.46\%} & \dcell{-0.39\%}
& \acell{-4.75\%}
& \dcell{-0.96\%} & \dcell{-2.62\%}
& \dcell{+0.59\%} & \dcell{-2.84\%}
& \acell{-0.18\%} \\

\cmidrule(lr){2-14}

& \textbf{HyperIMTS-Shuffle}
& $0.4626\pms{0.0177}$ & $0.4135\pms{0.0111}$
& $0.2480\pms{0.0020}$ & $0.3099\pms{0.0032}$
& $0.3049\pms{0.0009}$ & $0.3632\pms{0.0009}$
& --
& $0.0424\pms{0.0003}$ & $0.1199\pms{0.0018}$
& $0.2425\pms{0.0696}$ & $0.2948\pms{0.0035}$
& -- \\

& $\Delta(\%)$
& \dcell{-16.79\%} & \dcell{-11.16\%}
& \dcell{-14.08\%} & \dcell{-9.24\%}
& \dcell{-1.77\%} & \dcell{-0.94\%}
& \acell{-10.88\%}
& \dcell{-2.17\%} & \dcell{-4.81\%}
& \dcell{-22.66\%} & \dcell{-7.87\%}
& \acell{-12.41\%} \\

\bottomrule
\end{tabular}%
}
\caption{Time-preserving channel shuffling results. \texttt{*-Shuffle} models are trained on shuffled data and tested on the original test set; $\Delta(\%)=100 \times (\mathrm{Original}-\mathrm{Shuffle})/\mathrm{Original}$, with negative values indicating degradation.}
\label{tab:shuffle_abs}
\end{table*}
\noindent\textbf{Models.} We evaluate 16 existing neural ISMTS models that includes seven CS, one CPNI, and eight CPI models. Additionally, four CPNI and four CPI models developed using our proposed channel-partition methodology are included. \\
\noindent \textbf{Hyperparameter Search.}  We conduct a grid search over key hyperparameters and select the configuration with the lowest validation loss; search spaces and the configurations of parameter-matched pairs are provided in the Appendix. All results are averaged over five random seeds, with $\pm$ denoting the standard deviation.\\
\noindent\textbf{Prediction Benchmark.} \cref{tab:main_results_by_taxonomy_mse} summarizes prediction performance (in terms of the MSE error) for all ISMTS prediction models across five benchmark dataset. The results are organized using proposed channel representation classes.
Channel partitioned models occupy top-three positions across all the benchmarks, with both CPNI and CPI approaches among the leading methods. The advantage is pronounced on MIMIC-III and MIMIC-IV, which have the highest channel counts and missingness rates. In contrast, the smaller gap on USHCN indicates that strong CS models remain competitive in this low-dimensional setting. GRUwE is the best-performing CS model on all five datasets and is particularly competitive on USHCN. APN achieves strong performance without cross-channel interactions, outperforming every CS model on four of five datasets. 
Although \cref{tab:main_results_by_taxonomy_mse} reveals a consistent empirical advantage for CP models, differences in temporal modeling, cross-channel interaction mechanisms, and missing-data representations confound the comparison, preventing attribution of these gains to channel partitioning alone. We therefore isolate its contribution by comparing representative CS models with parameter-matched CPNI variants that preserve their temporal components while eliminating cross-channel interactions.\\
\noindent \textbf{CS-CPNI Comparison.}
We compare representative CS models with parameter-matched CPNI variants (matched by adjusting hidden size and depth), reporting relative improvements in \cref{fig:cpni_pairwise_radar} and absolute performance in \cref{tab:pairwise_cp_vs_cs} in the Appendix. Despite eliminating cross-channel interactions, CPNI variants reduce both MSE and MAE in all 20 model-dataset comparisons, demonstrating that the benefits of channel partitioning generalize across datasets and temporal mechanisms. The gains are pronounced on MIMIC-IV, where every CPNI variant substantially outperforms its CS counterpart, and, across datasets, gains grow with the number of channels relative to the number of samples (\cref{tab:gain_vs_cn}). Remarkably, if included in \cref{tab:main_results_by_taxonomy_mse}, CPNI-GRUwE would rank second on USHCN and third on every other dataset. Together with shared-weight variants that CPNI also outperforms (\cref{tab:cpni_sw}), these experiments show that ISMTS prediction model generalization depends critically on how channels are represented and parameterized, how cross-channel interactions are introduced, and if these interactions can be learned effectively from limited observational data.
\\
\begin{table}[t]
\centering
\scriptsize
\setlength{\tabcolsep}{2.5pt}
\renewcommand{\arraystretch}{1.15}
\begin{tabular}{@{}lcccc@{}}
\toprule
\textbf{Model}
& \textbf{Physionet}
& \textbf{MIMIC-IV}
& \textbf{MIMIC-III}
& \textbf{Avg.} \\
\midrule

\textbf{CPSI-GRUwE}
& \shortstack{$0.3030$\\{\scriptsize$(\downarrow 0.46\%)$}}
& \shortstack{$0.2229$\\{\scriptsize$(\downarrow 0.98\%)$}}
& \shortstack{$0.4204$\\{\scriptsize$(\downarrow 1.84\%)$}}
& $\downarrow 1.09\%$ \\

\textbf{CPSI-CouplingFlow}
& \shortstack{$0.3028$\\{\scriptsize$(\downarrow 0.49\%)$}}
& \shortstack{$0.2246$\\{\scriptsize$(\downarrow 1.45\%)$}}
& \shortstack{$0.4230$\\{\scriptsize$(\downarrow 2.17\%)$}}
& $\downarrow 1.37\%$ \\

\textbf{CPSI-Warpformer}
& \shortstack{$0.3052$\\{\scriptsize$(\downarrow 1.04\%)$}}
& \shortstack{$0.2448$\\{\scriptsize$(\downarrow 10.72\%)$}}
& \shortstack{$0.4499$\\{\scriptsize$(\downarrow 7.60\%)$}}
& \dcell{\bm{\downarrow 6.45\%}} \\

\textbf{CPSI-GraFITi}
& \shortstack{$0.2974$\\{\scriptsize$(\downarrow 1.59\%)$}}
& \shortstack{$0.2154$\\{\scriptsize$(\downarrow 0.19\%)$}}
& \shortstack{$0.3903$\\{\scriptsize$(\downarrow 1.44\%)$}}
& $\downarrow 1.07\%$ \\

\textbf{CPSI-HyperIMTS}
& \shortstack{$0.2978$\\{\scriptsize$(\downarrow 0.60\%)$}}
& \shortstack{$0.2106$\\{\scriptsize$(\downarrow 3.13\%)$}}
& \shortstack{$0.3876$\\{\scriptsize$(\downarrow 2.15\%)$}}
& $\downarrow 1.96\%$ \\

\midrule
\textbf{Avg. reduction}
& $\downarrow 0.84\%$
& \dcell{\bm{\downarrow 3.29\%}}
& $\downarrow 3.04\%$
& \\
\bottomrule
\end{tabular}

\caption{CPSI model MSEs and relative drop w.r.t. CPI on high-dimensional ISMTS datasets.}
\label{tab:cpsi_high_dimensional}
\end{table}
\noindent\textbf{CPNI-CPI Comparison.} 
CPNI models eliminate cross-channel interactions by learning a separate prediction function for each channel. As introduced previously, we construct their CPI counterparts by first processing each channel independently and then applying multi-head self-attention across all channel--time latent representations, thereby enabling explicit information exchange between channels. We apply this interaction mechanism to our strongest CPNI models: GRU, GRUwE, and CouplingFlow backbones along with GraFITi. As shown in \cref{tab:main_results_by_taxonomy_mse}, across all 12 clinical comparisons, CPI consistently outperforms its CPNI counterpart, with the largest gains on MIMIC-III and MIMIC-IV. Among the CPI variants, CPI-GraFITi achieves the best performance on every clinical dataset and the lowest MIMIC-IV MSE among all models in \cref{tab:main_results_by_taxonomy_mse}.
The consistent improvements across multiple backbones demonstrate that self-attention over channel–time representations is an effective and broadly applicable strategy for introducing cross-channel interactions into CPNI architectures.\\
\noindent\textbf{CPI-CPSI Comparison.}
The number of possible cross-channel interactions in CPI models grows quadratically with the number of channels. CPSI models address this complexity by imposing a binary interaction mask extracted using the proposed cross-correlation heuristic, restricting information exchange to selected channel pairs. As shown in \cref{tab:cpsi_high_dimensional}, CPSI consistently improves performance on the high-dimensional ISMTS datasets, with particularly large gains on MIMIC-IV and for the Warpformer and HyperIMTS models. In contrast, \cref{tab:cpi_cpsi_comparison} shows that selective masking provides only modest or no improvements on the lower-dimensional USHCN and Activity datasets, suggesting that its benefits are most pronounced when the space of potential cross-channel interactions is large. In \cref{tab:cpsi_controls}, CPSI also outperforms random and correlation-ranked masks of identical density, indicating that its gains stem from reliability-based selection rather than sparsification alone. \\
\noindent\textbf{Sample efficiency of CPNI models.} 
By restricting each channel’s predictions to its own history, CPNI models impose a structural constraint that, when appropriate, can improve generalization from limited data. We test this hypothesis by training CS and CPNI models on progressively smaller fractions of the training split (as small as 5\%) on the Physionet, MIMIC-III, and Activity datasets. For each model, we hold the architecture and hyperparameter configuration fixed across training fractions, vary only the number of training examples, and evaluate all configurations on a fixed test set. Due to limited space, complete results are reported in the Appendix, with representative comparisons shown in \cref{fig:dataset_size_activity}. We observe that CPNI consistently outperforms its matched CS counterpart, achieving lower error across every dataset, model, training fraction, and evaluation metric. Its advantage is generally preserved as the training set shrinks and is amplified for some models (GRUwE, in particular). Moreover, with only 50\% of the available training data, CPNI matches or surpasses the corresponding full-data CS model in 11 out of 12 comparisons. Overall, these results provide strong empirical evidence that channel-partitioning improves both predictive accuracy and sample efficiency.\\
\noindent\textbf{Analysis of cross-channel interactions in CPI models.} 
CPNI's strong predictive performance raises a natural question: \textit{to what extent do strong CPI models rely on cross-channel dependencies for prediction?} To answer this, architectural comparisons are insufficient because models may capture different cross-channel dependencies (e.g., joint missingness, co-observation, or value relationships). We therefore introduce a model-agnostic, time-preserving channel-shuffling probe that breaks sample-level alignment across channels while exactly preserving each channel’s temporal structure, observation pattern, observation–target pairing, and empirical marginal distribution. For each model, we train two instances under identical hyperparameters: one on the original training set and one on the channel-shuffled training set generated by the transformation in \cref{alg:channel_shuffling} (in the Appendix). On the held-out set, where the original channel alignment is preserved, the performance gap provides a direct, model-based measure of the predictive value derived from cross-channel dependencies. 
Because permutations are sampled independently per channel, the shuffle introduces no \textit{new} cross-channel dependencies, and any channel pair retains its original alignment with probability only $1/N$ (\cref{prop:source_overlap}).
As shown in \cref{tab:shuffle_abs}, the CPNI control changes by less than 0.5\% on clinical data, confirming that the shuffle preserves channel-specific information. In contrast, shuffling increases CPI model MSE by 8\% on average across clinical benchmarks. Cross-channel information therefore remains useful but provides modest predictive value to these models.\\
\textbf{Conclusion.}
We study ISMTS models through the lens of channel representation. Across architectures and datasets, our benchmarks show that systematically transforming channel-shared models into channel-partitioned models and then introducing cross-channel interactions yields consistent gains. Selectively restricting these interactions provides further improvements, particularly in high-dimensional clinical settings where modeling all channel pairs adds unnecessary complexity. Finally, the limited degradation of CPI models under channel shuffling indicates that cross-channel information remains useful but provides modest predictive value to these models. Together, these findings establish channel partitioning with selective interactions as an effective design principle for ISMTS prediction.

\noindent \textbf{Acknowledgments.} The research work in this paper was supported in part by NIH grants R01 EB032752, and S10 OD028483. The content of this paper is solely the responsibility of the authors and does not necessarily represent the official views of the NIH.

\bibliography{aaai2027}


\newpage
\onecolumn

\begin{center}
    {\LARGE\bfseries Technical Appendix}
\end{center}
\section{Time-Preserving Channel Shuffling Operation}
In this section, we introduce the proposed time-preserving channel-shuffling operation. For each channel, the operation independently permutes complete channel-specific observation--target pairs across samples. Consequently, each channel retains its original observation values, timestamps, missingness pattern, temporal ordering, and input--target correspondence, while its sample-level alignment with other channels is disrupted. Because source indices are drawn independently across channels, the channels within a shuffled sample are independent given the training set, so the operation introduces no new cross-channel dependencies. The random seed fixes the independently sampled permutations, making the transformation reproducible. \Cref{alg:channel_shuffling} presents the procedure, and following that, \cref{prop:source_overlap} shows that the probability of channels within a shuffled sample originating from the same source sample vanishes as the dataset size grows relative to the number of channels.
\begin{algorithm}[H]
\caption{Time-Preserving Channel Shuffling Operation}
\label{alg:channel_shuffling}
\textbf{Input}: Training set $\mathcal{D}$ with $N$ samples; seed $s$; \\\# of channels $C$\\
\textbf{Output}: Shuffled training set $\widetilde{\mathcal{D}}$
\begin{algorithmic}
\STATE Initialize the random generator with seed $s$
\STATE $\widetilde{\mathcal{D}} \leftarrow \emptyset$
\FOR{each channel $c\in\{1,\ldots,C\}$}
    \STATE Independently sample a uniformly random permutation
    \STATE $\pi_c:\{1,\ldots,N\}\rightarrow\{1,\ldots,N\}$
\ENDFOR
\FOR{$n=1,\ldots,N$}
    \FOR{$c=1,\ldots,C$}
        \STATE $d \leftarrow \pi_c(n)$
        \STATE $\widetilde{\mathcal{X}}^{(n)}_c
               \leftarrow \mathcal{X}^{(d)}_c$
        \STATE $\widetilde{\mathcal{Y}}^{(n)}_c
               \leftarrow \mathcal{Y}^{(d)}_c$
    \ENDFOR
    \STATE Add $(\widetilde{\mathcal{X}}^{(n)},
                 \widetilde{\mathcal{Y}}^{(n)})$
           to $\widetilde{\mathcal{D}}$
\ENDFOR

\STATE \textbf{return} $\widetilde{\mathcal{D}}$
\end{algorithmic}
\end{algorithm}

\begin{proposition}[\textbf{Vanishing source overlap under channel shuffling}]
\label{prop:source_overlap}
Suppose that $\pi_1,\ldots,\pi_C$ are sampled independently
and uniformly from the permutations of $\{1,\ldots,N\}$.
For any shuffled sample $n$ and any distinct channels
$c\neq c'$,
\[
    \Pr\!\left[\pi_c(n)=\pi_{c'}(n)\right]
    = \frac{1}{N}.
\]
Let
\[
    K_n
    =
    \sum_{1\leq c<c'\leq C}
    \mathbf{1}\!\left\{
        \pi_c(n)=\pi_{c'}(n)
    \right\}
\]
denote the number of channel pairs in sample $n$ that
originate from the same source sample. Then
\[
    \mathbb{E}[K_n]
    = \frac{\binom{C}{2}}{N}.
\]
Moreover, when $C\leq N$,
\[
\Pr(K_n\geq1)
=1-\prod_{j=0}^{C-1}(1-j/N)
\leq \frac{\binom{C}{2}}{N}.
\]
Thus, the probability of any source-sample collision within a
shuffled sample approaches zero when $C=o(\sqrt{N})$.
\end{proposition}

\begin{proof}
Fix a shuffled sample index $n$ and define
\[
    X_c := \pi_c(n), \qquad c\in\{1,\ldots,C\}.
\]
Because $\pi_c$ is sampled uniformly from the $N!$ permutations of
$\{1,\ldots,N\}$, the image of the fixed index $n$ is uniformly
distributed over $\{1,\ldots,N\}$. Indeed, for any $i\in\{1,\ldots,N\}$,
exactly $(N-1)!$ permutations satisfy $\pi_c(n)=i$, and hence
\[
    \Pr(X_c=i)
    =
    \frac{(N-1)!}{N!}
    =
    \frac{1}{N}.
\]
Moreover, because the permutations $\pi_1,\ldots,\pi_C$ are sampled
independently across channels, the random variables
$X_1,\ldots,X_C$ are independent.

Now fix two distinct channels $c\neq c'$. Conditioning on the source
index selected by channel $c$ gives
\begin{align*}
    \Pr(X_c=X_{c'})
    &=
    \sum_{i=1}^{N}
    \Pr(X_c=i,X_{c'}=i) \\
    &=
    \sum_{i=1}^{N}
    \Pr(X_c=i)\Pr(X_{c'}=i) \\
    &=
    N\left(\frac{1}{N}\right)^2
    =
    \frac{1}{N}.
\end{align*}
Therefore, if
\[
    I_{c,c'}
    :=
    \mathbf{1}\{X_c=X_{c'}\},
\]
then $\mathbb{E}[I_{c,c'}]=1/N$. Since
\[
    K_n
    =
    \sum_{1\leq c<c'\leq C} I_{c,c'},
\]
linearity of expectation yields
\[
    \mathbb{E}[K_n]
    =
    \sum_{1\leq c<c'\leq C}
    \mathbb{E}[I_{c,c'}]
    =
    \binom{C}{2}\frac{1}{N}.
\]
This argument does not require the pairwise collision indicators
$I_{c,c'}$ to be independent.

It remains to compute the probability of at least one collision. When
$C\leq N$, the event $\{K_n=0\}$ occurs precisely when
$X_1,\ldots,X_C$ are all distinct. The first channel may select any
source index. Conditional on the first $j$ channels having selected
distinct indices, channel $j+1$ must avoid those $j$ indices, which
occurs with probability $(N-j)/N=1-j/N$. Consequently,
\[
    \Pr(K_n=0)
    =
    \prod_{j=0}^{C-1}\left(1-\frac{j}{N}\right),
\]
and hence
\[
    \Pr(K_n\geq 1)
    =
    1-
    \prod_{j=0}^{C-1}\left(1-\frac{j}{N}\right).
\]

Alternatively, the event $\{K_n\geq1\}$ is the union of the pairwise
collision events. Applying the union bound gives
\begin{align*}
    \Pr(K_n\geq1)
    &=
    \Pr\left(
        \bigcup_{1\leq c<c'\leq C}
        \{X_c=X_{c'}\}
    \right) \\
    &\leq
    \sum_{1\leq c<c'\leq C}
    \Pr(X_c=X_{c'}) \\
    &=
    \frac{\binom{C}{2}}{N}.
\end{align*}
Finally, if $C=o(\sqrt{N})$, then $C^2/N\to0$, and therefore
\[
    \Pr(K_n\geq1)
    \leq
    \frac{C(C-1)}{2N}
    \leq
    \frac{C^2}{2N}
    \longrightarrow 0.
\]
Thus, with probability tending to one, all channels within a shuffled
sample originate from distinct source samples.
\end{proof}

\section{Channel-Partitioned with Selective Interactions}
\noindent\textbf{Extracting interaction mask.} We identify selective interactions from the training data by estimating lag-aware correlations for each ordered channel pair, aggregating them across sufficiently supported temporal-lag bins, and using sample-level bootstrapping to quantify their reliability. A directed interaction is retained only when the lower bound of its 95\% bootstrap confidence interval exceeds a predefined dependency threshold ($\rho_{\min}$). We use absolute correlations because the interaction mask represents the presence and strength of a dependency rather than its sign: both positive and negative associations may provide useful cross-channel information. Taking the absolute value also prevents associations with opposing signs across lag bins from canceling during aggregation. The complete procedure is summarized in \Cref{alg:dependency_extraction}. In our experiments, we fix $B=1000$ bootstrap replicates and
$K=25$ lag bins, and tune
$\tau_{\max}\in\{0.08,0.10,0.15,0.20\}$ in normalized time units and
$\rho_{\min}\in\{0.15,0.25,0.30\}$ using validation MSE.
The resulting masks are sparse: they retain 7.46\%, 2.63\%, and 4.12\% of all directed channel pairs on Physionet, MIMIC-III, and MIMIC-IV, respectively. Mask extraction is performed once, offline, on the training split, and takes 37, 84, and 127 seconds on these datasets.

\begin{algorithm}[H]
\caption{Extracting Interaction Mask}
\label{alg:dependency_extraction}
\begin{algorithmic}[1]

\REQUIRE Training dataset $\mathcal{D}$ with $C$ channels;
maximum lag $\tau_{\max}$; number of lag bins $K$;
minimum support thresholds; dependency threshold $\rho_{\min}$;
number of bootstrap replicates $B$

\ENSURE Directed interaction mask
$\mathcal{G}=(\mathcal{V},\mathcal{E})$

\STATE Initialize $\mathcal{V}\leftarrow\{1,\ldots,C\}$ and
$\mathcal{E}\leftarrow\emptyset$

\STATE Partition $[0,\tau_{\max}]$ into $K$ lag bins

\FOR{each ordered channel pair $(s,t)$ such that $s\neq t$}
    \STATE Collect temporally valid source--target observation pairs
    from the training samples

    \STATE Group the observation pairs according to their temporal lags

\ENDFOR

\FOR{each bootstrap replicate $b\in\{1,\ldots,B\}$}
    \STATE Resample the training samples with replacement

    \FOR{each ordered channel pair $(s,t)$}
        \STATE Compute the Pearson correlation within each supported
        lag bin

\STATE Aggregate the absolute lag-specific correlations into the
support-weighted dependency score
\[
R_{s,t}^{(b)}
=
\frac{
    \displaystyle\sum_{k\in\mathcal{K}_{s,t}^{(b)}}
    w_{s,t,k}^{(b)}
    \left|\rho_{s,t,k}^{(b)}\right|
}{
    \displaystyle\sum_{k\in\mathcal{K}_{s,t}^{(b)}}
    w_{s,t,k}^{(b)}
}
\]
    \ENDFOR
\ENDFOR

\FOR{each ordered channel pair $(s,t)$}
    \STATE Estimate the lower bound $L_{s,t}$ of the $95\%$ bootstrap
    confidence interval from $\{R_{s,t}^{(b)}\}_{b=1}^{B}$

    \IF{$L_{s,t}>\rho_{\min}$}
        \STATE Add the directed interaction $s\rightarrow t$ to
        $\mathcal{E}$
    \ENDIF
\ENDFOR

\STATE \textbf{return} $\mathcal{G}=(\mathcal{V},\mathcal{E})$

\end{algorithmic}
\end{algorithm}
\noindent\textbf{Imposing Selective Interactions.} We modify the CPI models to impose the binary interaction masks to derive their CPSI model counterparts. In particular, we apply the same attention masking strategy for CPI models that utilize the proposed multi-head attention channel-time multi-head attention layer, while applying model-specific masking in HyperIMTS and Warpformer. We describe them in more detail below:
\begin{itemize}[
    leftmargin=1.2em,
    labelsep=0.4em,
    itemsep=0pt,
    topsep=1pt,
    parsep=0pt,
    partopsep=0pt
]
    \item \textbf{CPSI-HyperIMTS:} We mask two attention mechanisms: observation-node self-attention i.e., attention among nodes representing individual channel observations at specific times, in every layer and inter-variable hyperedge attention in the final layer.
    \item \textbf{CPSI-Warpformer:} We mask cross-channel attention in every encoder layer
and at every warped temporal scale i.e., attention among channels at the same aligned
time position. A target channel attends only to source channels with a retained
$s\!\rightarrow\!t$ edge, while within-channel temporal attention and temporal
warping remain unmasked.
\item \textbf{CPSI-CouplingFlow/CPSI-GRUwE/CPSI-GraFITi:}
For these models, the corresponding CPI models apply self-attention over channel--time
representations. Their CPSI variants mask this attention so that each target
channel attends only to source channels with a retained interaction edge,
while preserving same-channel attention interaction.
\end{itemize}

\section{Sample Efficiency of Channel-Partitioned Models}
We report the MSE and MAE of four pairs of parameter-matched CS-CPNI models trained on 50\%, 75\%, and 100\% of the available training data across three diverse datasets from our prediction benchmark: Physionet, MIMIC-III, and Activity. The test set remains fixed across all runs.
\begin{table}[H]
\centering
\scriptsize
\setlength{\tabcolsep}{2pt}
\renewcommand{\arraystretch}{1.1}
\begin{tabular}{lcccccc}
\toprule
\multirow{3}{*}{\textbf{Models}}
& \multicolumn{6}{c}{\textbf{Physionet}} \\
\cmidrule(lr){2-7}
& \multicolumn{2}{c}{\textbf{50\%}}
& \multicolumn{2}{c}{\textbf{75\%}}
& \multicolumn{2}{c}{\textbf{100\%}} \\
\cmidrule(lr){2-3}
\cmidrule(lr){4-5}
\cmidrule(lr){6-7}
& \textbf{MSE} & \textbf{MAE}
& \textbf{MSE} & \textbf{MAE}
& \textbf{MSE} & \textbf{MAE} \\
\midrule

\textbf{GRU}
& $0.3726\pms{0.0013}$ & $0.4258 \pms{ 0.0007}$ & $0.3648\pms{0.0012}$ & $0.4209 \pms{0.0012}$ & $0.3614\pms{0.0023}$ & $0.4160\pms{0.0019}$ \\

\textbf{CPNI-GRU}
& $0.3379\pms{0.0001}$ & $0.3955 \pms{0.0003}$  & $0.3358\pms{0.0002}$  &  $0.3920 \pms{0.0006}$ & $0.3346\pms{0.0005}$ & $0.3899 \pms{0.0012}$  \\

\lightmidrule

\textbf{GRUwE}
& $0.3414 \pms{0.0013}$ & $0.3992 \pms{0.0016}$ & $0.3345 \pms{0.0022}$ & $0.3933 \pms{ 0.0015}$ & $0.3265\pms{0.0025}$ & $0.3864\pms{0.0020}$ \\

\textbf{CPNI-GRUwE}
& $0.3104 \pms{0.0002}$ & $0.3631 \pms{0.0004}$ & $0.3083 \pms{0.0001}$ & $0.3613 \pms{0.0001}$ & $0.3071\pms{0.0006}$ & $0.3600\pms{0.0009}$ \\

\lightmidrule

\textbf{CouplingFlow}
& $0.4282\pms{0.0037}$ & $0.4637\pms{0.0025}$ & $0.4095\pms{0.0049}$ & $0.4499\pms{0.0030}$ & $0.4196\pms{0.0016}$ & $0.4604\pms{0.0014}$ \\

\textbf{CPNI-CouplingFlow}
& $0.3086\pms{0.0004}$ & $0.3622\pms{0.0002}$ & $0.3071\pms{0.0002}$ & $0.3609\pms{0.0002}$ & $0.3067\pms{0.0004}$ & $0.3602\pms{0.0002}$ \\

\lightmidrule

\textbf{mTAND}
& $0.3929 \pms{0.0042}$ & $0.4394\pms{ 0.0028}$ & $0.3787 \pms{0.0050}$ & $0.4284 \pms{0.0037}$ & $0.3739\pms{0.0031}$ & $0.4243 \pms{0.0028}$ \\

\textbf{CPNI-mTAND}
& $0.3232 \pms{0.0010}$ & $0.3744 \pms{ 0.0005}$ & $0.3221\pms{0.0017}$ & $0.3732\pms{0.0009}$ & $0.3212\pms{0.0010}$ & $0.3728\pms{0.0010}$ \\

\bottomrule
\end{tabular}
\caption{\textbf{(CS-CPNI Comparison)} MSE and MAE comparison on Physionet under different training-set sizes.}
\label{tab:physionet_sample_efficiency}
\end{table}

\begin{table}[H]
\centering
\scriptsize
\setlength{\tabcolsep}{4pt}
\renewcommand{\arraystretch}{1.1}
\begin{tabular}{lcccccc}
\toprule
\multirow{3}{*}{\textbf{Models}}
& \multicolumn{6}{c}{\textbf{MIMIC-III}} \\
\cmidrule(lr){2-7}
& \multicolumn{2}{c}{\textbf{50\%}}
& \multicolumn{2}{c}{\textbf{75\%}}
& \multicolumn{2}{c}{\textbf{100\%}} \\
\cmidrule(lr){2-3}
\cmidrule(lr){4-5}
\cmidrule(lr){6-7}
& \textbf{MSE} & \textbf{MAE}
& \textbf{MSE} & \textbf{MAE}
& \textbf{MSE} & \textbf{MAE} \\
\midrule

\textbf{GRU}
& $0.6555\pms{0.1421}$
& $0.5232\pms{0.0632}$
& $0.5540\pms{0.0055}$
& $0.4723\pms{0.0038}$
& $0.5293\pms{0.0079}$
& $0.4608\pms{0.0051}$ \\

\textbf{CPNI-GRU}
& $0.5075\pms{0.0038}$
& $0.4394\pms{0.0020}$
& $0.5021\pms{0.0024}$
& $0.4337\pms{0.0017}$
& $0.4959\pms{0.0011}$
& $0.4286\pms{0.0005}$ \\

\lightmidrule

\textbf{GRUwE}
& $0.5380\pms{0.0036}$
& $0.4630\pms{0.0023}$
& $0.5160\pms{0.0032}$
& $0.4496\pms{0.0033}$
& $0.4902\pms{0.0014}$
& $0.4349\pms{0.0021}$ \\

\textbf{CPNI-GRUwE}
& $0.4727\pms{0.0025}$
& $0.4098\pms{0.0004}$
& $0.4703\pms{0.0052}$
& $0.4081\pms{0.0040}$
& $0.4594\pms{0.0031}$
& $0.4007\pms{0.0029}$ \\

\lightmidrule

\textbf{CouplingFlow}
& $0.7204\pms{0.0085}$
& $0.5586\pms{0.0044}$
& $0.6883\pms{0.0103}$
& $0.5450\pms{0.0040}$
& $0.7167\pms{0.0025}$
& $0.5490\pms{0.0013}$ \\

\textbf{CPNI-CouplingFlow}
& $0.4641\pms{0.0004}$
& $0.4046\pms{0.0002}$
& $0.4596\pms{0.0011}$
& $0.4015\pms{0.0005}$
& $0.4561\pms{0.0013}$
& $0.3998\pms{0.0008}$ \\

\lightmidrule

\textbf{mTAND}
& $0.9237\pms{0.0176}$
& $0.6584\pms{0.0045}$
& $0.9058\pms{0.0427}$
& $0.6545\pms{0.0199}$
& $0.8988\pms{0.0289}$
& $0.6472\pms{0.0147}$ \\

\textbf{CPNI-mTAND}
& $0.6660\pms{0.0528}$
& $0.5101\pms{0.0149}$
& $0.6498\pms{0.0186}$
& $0.5059\pms{0.0066}$
& $0.6188\pms{0.0354}$ & $0.4965\pms{0.0136}$ \\

\bottomrule
\end{tabular}
\caption{\textbf{(CS-CPNI Comparison)} MSE and MAE comparison on MIMIC-III under different training-set sizes.}
\label{tab:mimic_iii_percentage}
\end{table}

\begin{table}[H]
\centering
\scriptsize
\setlength{\tabcolsep}{4pt}
\renewcommand{\arraystretch}{1.1}
\begin{tabular}{lcccccc}
\toprule
\multirow{3}{*}{\textbf{Models}}
& \multicolumn{6}{c}{\textbf{Activity}} \\
\cmidrule(lr){2-7}
& \multicolumn{2}{c}{\textbf{50\%}}
& \multicolumn{2}{c}{\textbf{75\%}}
& \multicolumn{2}{c}{\textbf{100\%}} \\
\cmidrule(lr){2-3}
\cmidrule(lr){4-5}
\cmidrule(lr){6-7}
& \textbf{MSE} & \textbf{MAE}
& \textbf{MSE} & \textbf{MAE}
& \textbf{MSE} & \textbf{MAE} \\
\midrule

\textbf{GRU}
& $0.3051\pms{0.0021}$
& $0.4083\pms{0.0013}$
& $0.2690\pms{0.0084}$
& $0.3866\pms{0.0054}$
& $0.1399\pms{0.0064}$
& $0.2876\pms{0.0057}$ \\

\textbf{CPNI-GRU}
& $0.1953\pms{0.0034}$
& $0.3243\pms{0.0027}$
& $0.1505\pms{0.0015}$
& $0.2832\pms{0.0012}$
& $0.1221\pms{0.0023}$
& $0.2535\pms{0.0021}$ \\

\lightmidrule

\textbf{GRUwE}
& $0.0580\pms{0.0026}$
& $0.1656\pms{0.0068}$
& $0.0576\pms{0.0027}$
& $0.1651\pms{0.0066}$
& $0.0578\pms{0.0020}$
& $0.1644\pms{0.0034}$ \\

\textbf{CPNI-GRUwE}
& $0.0462\pms{0.0008}$
& $0.1321\pms{0.0036}$
& $0.0445\pms{0.0008}$
& $0.1265\pms{0.0033}$
& $0.0432\pms{0.0004}$
& $0.1197\pms{0.0013}$ \\

\lightmidrule

\textbf{CouplingFlow}
& $0.2126\pms{0.0108}$
& $0.3523\pms{0.0090}$
& $0.1793\pms{0.0065}$
& $0.3201\pms{0.0057}$
& $0.1680\pms{0.0033}$
& $0.3088\pms{0.0035}$ \\

\textbf{CPNI-CouplingFlow}
& $0.0449\pms{0.0003}$
& $0.1271\pms{0.0010}$
& $0.0431\pms{0.0001}$
& $0.1200\pms{0.0001}$
& $0.0428\pms{0.0002}$
& $0.1193\pms{0.0007}$ \\

\lightmidrule

\textbf{mTAND}
& $0.0993\pms{0.0022}$
& $0.2324\pms{0.0031}$
& $0.0912\pms{0.0030}$
& $0.2208\pms{0.0052}$
& $0.0793\pms{0.0064}$
& $0.1991\pms{0.0102}$ \\

\textbf{CPNI-mTAND}
& $0.0459\pms{0.0006}$
& $0.1283\pms{0.0017}$
& $0.0463\pms{0.0005}$
& $0.1303\pms{0.0015}$
& $0.0455\pms{0.0005}$
& $0.1277\pms{0.0006}$ \\

\bottomrule
\end{tabular}
\caption{\textbf{(CS-CPNI Comparison)} MSE and MAE comparison on Activity under different training-set sizes.}
\label{tab:human_activity_percentage}
\end{table}

\noindent\textbf{Sample efficiency in low-data regimes.}
To test if the advantage of channel partitioning persists as training data become scarce, we further reduce the training set to 5\% and 25\% on MIMIC-III and Activity for the GRUwE, CouplingFlow, and mTAND pairs, using the same protocol as above. \Cref{tab:low_data_efficiency} reports the mean and standard deviation over five seeds. CPNI achieves lower MSE and MAE than its CS counterpart in all settings, with MSE reductions of 17--74\% at 5\%, and outperforms the corresponding full-data CS model in 5 of 6 settings at 25\% and 3 of 6 settings at 5\%.

\begin{table}[H]
\centering
\scriptsize
\setlength{\tabcolsep}{4pt}
\renewcommand{\arraystretch}{1.1}
\resizebox{\textwidth}{!}{%
\begin{tabular}{lcccccccc}
\toprule
\multirow{3}{*}{\textbf{Models}}
& \multicolumn{4}{c}{\textbf{MIMIC-III}}
& \multicolumn{4}{c}{\textbf{Activity}} \\
\cmidrule(lr){2-5}
\cmidrule(lr){6-9}
& \multicolumn{2}{c}{\textbf{5\%}}
& \multicolumn{2}{c}{\textbf{25\%}}
& \multicolumn{2}{c}{\textbf{5\%}}
& \multicolumn{2}{c}{\textbf{25\%}} \\
\cmidrule(lr){2-3}
\cmidrule(lr){4-5}
\cmidrule(lr){6-7}
\cmidrule(lr){8-9}
& \textbf{MSE} & \textbf{MAE}
& \textbf{MSE} & \textbf{MAE}
& \textbf{MSE} & \textbf{MAE}
& \textbf{MSE} & \textbf{MAE} \\
\midrule

\textbf{GRUwE}
& $0.6901\pms{0.0072}$ & $0.5382\pms{0.0052}$
& $0.5684\pms{0.0032}$ & $0.4786\pms{0.0017}$
& $0.1504\pms{0.0147}$ & $0.2976\pms{0.0188}$
& $0.0696\pms{0.0025}$ & $0.1846\pms{0.0052}$ \\

\textbf{CPNI-GRUwE}
& $0.5696\pms{0.0013}$ & $0.4692\pms{0.0008}$
& $0.4976\pms{0.0012}$ & $0.4259\pms{0.0006}$
& $0.0704\pms{0.0018}$ & $0.1792\pms{0.0020}$
& $0.0472\pms{0.0007}$ & $0.1328\pms{0.0022}$ \\

\lightmidrule

\textbf{CouplingFlow}
& $0.9656\pms{0.0119}$ & $0.6673\pms{0.0055}$
& $0.7731\pms{0.0132}$ & $0.5854\pms{0.0048}$
& $0.3141\pms{0.0453}$ & $0.4097\pms{0.0230}$
& $0.2227\pms{0.0036}$ & $0.3623\pms{0.0033}$ \\

\textbf{CPNI-CouplingFlow}
& $0.5591\pms{0.0012}$ & $0.4542\pms{0.0007}$
& $0.4786\pms{0.0029}$ & $0.4132\pms{0.0011}$
& $0.0833\pms{0.0030}$ & $0.2083\pms{0.0064}$
& $0.0522\pms{0.0006}$ & $0.1504\pms{0.0017}$ \\

\lightmidrule

\textbf{mTAND}
& $0.9410\pms{0.0320}$ & $0.6631\pms{0.0106}$
& $0.9326\pms{0.0451}$ & $0.6578\pms{0.0177}$
& $0.3257\pms{0.0473}$ & $0.4281\pms{0.0318}$
& $0.1557\pms{0.0146}$ & $0.3068\pms{0.0164}$ \\

\textbf{CPNI-mTAND}
& $0.6995\pms{0.0040}$ & $0.5343\pms{0.0042}$
& $0.6742\pms{0.0116}$ & $0.5235\pms{0.0046}$
& $0.2057\pms{0.0125}$ & $0.3393\pms{0.0116}$
& $0.0501\pms{0.0018}$ & $0.1343\pms{0.0035}$ \\

\bottomrule
\end{tabular}%
}
\caption{\textbf{(CS-CPNI Comparison)} MSE and MAE comparison on MIMIC-III and Activity with 5\% and 25\% of the training data.}
\label{tab:low_data_efficiency}
\end{table}

\noindent\textbf{Sample efficiency of existing CP methods.}
To test if the sample efficiency advantage extends beyond our paired CS--CPNI comparisons, we evaluate two existing models, APN (CPNI) and TimeCHEAT (CPI), under the same protocol on MIMIC-III and Activity, using identical training subsets and fixed validation and test sets (\cref{tab:strong_baseline_efficiency}). 
Consistent with our paired comparisons, with only 50\% of the training data, APN outperforms every full-data CS model on both datasets (\cref{tab:mimic_iii_percentage,tab:human_activity_percentage}).

\begin{table}[H]
\centering
\scriptsize
\setlength{\tabcolsep}{4pt}
\renewcommand{\arraystretch}{1.1}
\begin{tabular}{lcccccc}
\toprule
\multirow{3}{*}{\textbf{Models}}
& \multicolumn{3}{c}{\textbf{MIMIC-III}}
& \multicolumn{3}{c}{\textbf{Activity}} \\
\cmidrule(lr){2-4}
\cmidrule(lr){5-7}
& \textbf{50\%} & \textbf{75\%} & \textbf{100\%}
& \textbf{50\%} & \textbf{75\%} & \textbf{100\%} \\
& \textbf{MSE} & \textbf{MSE} & \textbf{MSE}
& \textbf{MSE} & \textbf{MSE} & \textbf{MSE} \\
\midrule
\textbf{APN}       & 0.4788 & 0.4749 & 0.4763 & 0.0551 & 0.0472 & 0.0442 \\
\textbf{TimeCHEAT} & 0.4924 & 0.4897 & 0.4786 & 0.0954 & 0.0807 & 0.0718 \\
\bottomrule
\end{tabular}
\caption{Test MSE (mean over five seeds) of existing CP methods under reduced training data on MIMIC-III and Activity.}
\label{tab:strong_baseline_efficiency}
\end{table}

\section{CS-CPNI-CPI Comparison}
In this section, we compare the channel-shared (CS), channel-partitioned without interactions (CPNI), and channel-partitioned with interactions (CPI) formulations of representative forecasting backbones. We consider four channel-shared models and their parameter-matched CPNI counterparts, together with CPI variants. Table~\ref{tab:pairwise_cp_vs_cs} reports the MSE and MAE across five benchmark datasets.

\begin{table}[H]
\centering
\tiny
\setlength{\tabcolsep}{1.2pt}
\renewcommand{\arraystretch}{1.1}
\begin{tabular}{lccccc ccccc}
\toprule
\multirow{2}{*}{\textbf{Models}}
& \multicolumn{2}{c}{\textbf{Physionet}}
& \multicolumn{2}{c}{\textbf{MIMIC-IV}}
& \multicolumn{2}{c}{\textbf{MIMIC-III}}
& \multicolumn{2}{c}{\textbf{USHCN}}
& \multicolumn{2}{c}{\textbf{Activity}} \\
\cmidrule(lr){2-3}
\cmidrule(lr){4-5}
\cmidrule(lr){6-7}
\cmidrule(lr){8-9}
\cmidrule(lr){10-11}

& \textbf{MSE} & \textbf{MAE}
& \textbf{MSE} & \textbf{MAE}
& \textbf{MSE} & \textbf{MAE}
& \textbf{MSE} & \textbf{MAE}
& \textbf{MSE} & \textbf{MAE} \\
\midrule

\textbf{GRU}
& $0.3614\pms{0.0023}$ & $0.4160\pms{0.0019}$ & $0.6312\pms{0.0162}$ & $0.5706\pms{0.0071}$ & $0.5293\pms{0.0079}$ & $0.4608\pms{0.0051}$ & $0.2025 \pms{0.0144}$ & $0.2910\pms{0.0031}$  & $0.1399\pms{0.0064}$ & $0.2876\pms{0.0057}$  \\
\textbf{CPNI-GRU}
& $0.3346\pms{0.0005}$ & $0.3899 \pms{0.0012}$ & $0.2651 \pms{0.0001}$ & $0.3261\pms{0.0000}$ & $0.4959\pms{0.0011}$ & $0.4286 \pms{0.0005}$ & $0.2004\pms{0.0039}$ & $0.2880\pms{0.0025}$ & $0.1221 \pms{0.0023}$ & $0.2535 \pms{0.0021}$ \\
\textbf{CPI-GRU} & $0.3257\pms{0.0008}$ & $0.3811\pms{0.0009}$ & $0.2420\pms{0.0014}$ & $0.3077\pms{0.0007}$ & $0.4455\pms{0.0036}$ & $0.4015\pms{0.0022}$ & $0.1969\pms{0.0141}$ & $0.2860\pms{0.0034}$ & $0.0982\pms{0.0076}$ & $0.2238\pms{0.0117}$ \\

\lightmidrule

\textbf{GRUwE}
& $0.3265\pms{0.0025}$ & $0.3864\pms{0.0020}$
& $0.3031\pms{0.0171}$ & $0.3666\pms{0.0120}$
& $0.4902\pms{0.0014}$ & $0.4349\pms{0.0021}$
& $0.1970\pms{0.0058}$ & $0.3058\pms{0.0065}$
& $0.0578\pms{0.0020}$ & $0.1644\pms{0.0034}$ \\
\textbf{CPNI-GRUwE}
& $0.3071\pms{0.0006}$ & $0.3600\pms{0.0009}$
& $0.2369\pms{0.0003}$ & $0.2948\pms{0.0002}$
& $0.4594\pms{0.0031}$ & $0.4007\pms{0.0029}$
& $0.1798\pms{0.0029}$ & $0.2810\pms{0.0019}$
& $0.0432 \pms{0.0004}$ & $0.1197 \pms {0.0013}$  \\

\textbf{CPI-GRUwE}
& $0.3044\pms{0.0006}$ & $0.3604\pms{0.0005}$
& $0.2251\pms{0.0025}$ & $0.2895\pms{0.0017}$
& $0.4283\pms{0.0018}$ & $0.3823\pms{0.0009}$
& $0.1785\pms{0.0060}$ & $0.2817\pms{0.0045}$
& $0.0430\pms{0.0002}$ & $0.1196\pms{0.0005}$ \\

\lightmidrule

\textbf{CouplingFlow} & $0.4196\pms{0.0016}$ & $0.4604\pms{0.0014}$
& $0.4737\pms{0.0018}$ & $0.4794\pms{0.0010}$
& $0.7167\pms{0.0025}$ & $0.5490\pms{0.0013}$
& $0.4168\pms{0.0429}$ & $0.3353\pms{0.0075}$
& $0.1680\pms{0.0033}$ & $0.3088\pms{0.0035}$
\\
\textbf{CPNI-CouplingFlow} & $0.3067\pms{0.0004}$ & $0.3602\pms{0.0002}$ &
 $0.2392\pms{0.0019}$ &  $0.2940\pms{0.0010}$& $0.4561\pms{0.0013}$ 
& $0.3998\pms{0.0008}$
& $0.1928\pms{0.0086}$ & $0.2879\pms{0.0054}$ &
$0.0428\pms{0.0002}$ & 
$0.1193\pms{0.0007}$\\

\textbf{CPI-CouplingFlow} & $0.3043\pms{0.0005}$ & $0.3595\pms{0.0007}$ & $0.2279\pms{0.0020}$ & $0.2886\pms{0.0012}$ & $0.4324\pms{0.0073}$ & $0.3864\pms{0.0040}$ & $0.1932\pms{0.0096}$ & $0.2842\pms{0.0040}$ & $0.0421\pms{0.0004}$ & $0.1178\pms{0.0021}$\\

\lightmidrule

\textbf{mTAND}
& $0.3739\pms{0.0031}$ & $0.4243 \pms{0.0028}$ & $0.5124\pms{0.0204}$ &  $0.5055 \pms{0.0100}$ & $0.8988\pms{0.0289}$ & $0.6472 \pms{0.0147}$ & $0.4946 \pms{0.0674}$ & $0.4889 \pms{0.0214}$ & $0.0793\pms{0.0064}$ & $0.1991\pms{0.0102}$ \\
\textbf{CPNI-mTAND}
& $0.3212\pms{0.0010}$ & $0.3728\pms{0.0010}$ & $0.2984\pms{0.0043}$ & $0.3487\pms{0.0027}$ & $0.6188\pms{0.0354}$ & $0.4965\pms{0.0136}$ & $0.4538\pms{0.0550}$ & $0.4721\pms{0.0261}$ &  $0.0455\pms{0.0005}$ & $0.1277\pms{0.0006}$ \\

\bottomrule
\end{tabular}
\caption{\textbf{CS-CPNI-CPI comparison} between representative channel-shared baselines and their parameter-matched channel-partitioned counterparts across five datasets.}
\label{tab:pairwise_cp_vs_cs}
\end{table}

\section{Shared-Weight Channel-Partitioned Ablation}
CPNI changes both how channel states are represented and how parameters are allocated. To separate the two, we evaluate parameter-matched shared-weight (SW) variants that apply a single model independently to each channel, so that each channel has its own state but all channels share parameters. As demonstrated in \cref{tab:cpni_sw}, CPNI outperforms SW in all six settings. For GRUwE, the SW variant does not consistently improve over its CS counterpart, whereas for CouplingFlow it does, suggesting that channel-specific parameters, which can capture heterogeneous channel dynamics, are important for realizing the gains from partitioning.

\begin{table}[H]
\centering
\scriptsize
\setlength{\tabcolsep}{6pt}
\renewcommand{\arraystretch}{1.1}
\begin{tabular}{lccc}
\toprule
\textbf{Models} & \textbf{USHCN} & \textbf{Physionet} & \textbf{MIMIC-III} \\
\midrule
\textbf{GRUwE}             & 0.1970 & 0.3265 & 0.4902 \\
\textbf{GRUwE-SW}          & 0.2500 & 0.3112 & 0.4955 \\
\textbf{CPNI-GRUwE}        & 0.1798 & 0.3071 & 0.4594 \\
\lightmidrule
\textbf{CouplingFlow}      & 0.4168 & 0.4196 & 0.7167 \\
\textbf{CouplingFlow-SW}   & 0.2971 & 0.3137 & 0.4964 \\
\textbf{CPNI-CouplingFlow} & 0.1928 & 0.3067 & 0.4561 \\
\bottomrule
\end{tabular}
\caption{Shared-weight ablation: test MSE (mean over five seeds) of CS models, parameter-matched shared-weight per-channel variants (SW), and CPNI models with channel-specific parameters.}
\label{tab:cpni_sw}
\end{table}

\section{CPI-CPSI Comparison}

Unrestricted cross-channel interactions can introduce noisy or spurious dependencies, motivating CPSI to restrict information exchange to a selected set of channel pairs. Compared with CPI, CPSI consistently improves both MSE and MAE on Physionet, MIMIC-IV, and MIMIC-III across all evaluated models. It also generally improves or matches performance on Activity, while gains on USHCN are model-dependent, with clear improvements for Warpformer and HyperIMTS.

\begin{table}[H]
\centering
\tiny
\setlength{\tabcolsep}{2pt}
\renewcommand{\arraystretch}{1.0}
\begin{tabular}{lccccc ccccc}
\toprule
\multirow{2}{*}{\textbf{Algorithm}}
& \multicolumn{2}{c}{\textbf{Physionet}}
& \multicolumn{2}{c}{\textbf{MIMIC-IV}}
& \multicolumn{2}{c}{\textbf{MIMIC-III}}
& \multicolumn{2}{c}{\textbf{USHCN}}
& \multicolumn{2}{c}{\textbf{Activity}} \\
\cmidrule(lr){2-3}
\cmidrule(lr){4-5}
\cmidrule(lr){6-7}
\cmidrule(lr){8-9}
\cmidrule(lr){10-11}
& \textbf{MSE} & \textbf{MAE}
& \textbf{MSE} & \textbf{MAE}
& \textbf{MSE} & \textbf{MAE}
& \textbf{MSE} & \textbf{MAE}
& \textbf{MSE} & \textbf{MAE} \\
\midrule

CPI-GRUwE
& $0.3044\pms{0.0006}$ & $0.3604\pms{0.0005}$
& $0.2251\pms{0.0025}$ & $0.2895\pms{0.0017}$
& $0.4283\pms{0.0018}$ & $0.3823\pms{0.0009}$
& $0.1785\pms{0.0060}$ & $0.2817\pms{0.0045}$
& $0.0430\pms{0.0002}$ & $0.1196\pms{0.0005}$ \\

\textbf{CPSI-GRUwE}
& $0.3030\pms{0.0004}$ & $0.3587\pms{0.0003}$
& $0.2229\pms{0.0008}$ & $0.2887\pms{0.0011}$
& $0.4204\pms{0.0024}$ & $0.3822\pms{0.0012}$
& $0.1792\pms{0.0071}$ & $0.2823\pms{0.0027}$ & $0.0428\pms{0.0004}$ & $0.1196\pms{0.0003}$ \\

\lightmidrule

CPI-CouplingFlow
& $0.3043\pms{0.0005}$ & $0.3595\pms{0.0007}$
& $0.2279\pms{0.0020}$ & $0.2886\pms{0.0012}$
& $0.4324\pms{0.0073}$ & $0.3864\pms{0.0040}$
& $0.1932\pms{0.0096}$ & $0.2842\pms{0.0040}$
& $0.0421\pms{0.0004}$ & $0.1178\pms{0.0021}$ \\

\textbf{CPSI-CouplingFlow}
& $0.3028\pms{0.0003}$ & $0.3584\pms{0.0008}$
& $0.2246\pms{0.0005}$ & $0.2876\pms{0.0007}$
& $0.4230\pms{0.0019}$ & $0.3827\pms{0.0022}$
& $0.1934\pms{0.0068}$ & $0.2844\pms{0.0028}$ & $0.0422\pms{0.0002}$ & $0.1178\pms{0.0015}$ \\

\lightmidrule

CPI-GraFITi
& $0.3022\pms{0.0014}$ & $0.3606\pms{0.0013}$
& $0.2158\pms{0.0006}$ & $0.2810\pms{0.0004}$
& $0.3960\pms{0.0022}$ & $0.3718\pms{0.0017}$
& $0.1880\pms{0.0028}$ & $0.2815\pms{0.0024}$
& $0.0418\pms{0.0001}$ & $0.1157\pms{0.0008}$ \\

\textbf{CPSI-GraFITi}
& $0.2974\pms{0.0014}$ & $0.3580\pms{0.0010}$
& $0.2154\pms{0.0006}$ & $0.2801\pms{0.0007}$
& $0.3903\pms{0.0063}$ & $0.3666\pms{0.0010}$
& $0.1893\pms{0.0017}$ & $0.2819\pms{0.0020}$ & $0.0418\pms{0.0002}$ & $0.1154\pms{0.0003}$ \\

\lightmidrule

Warpformer
& $0.3084\pms{0.0007}$ & $0.3667\pms{0.0009}$
& $0.2742\pms{0.0023}$ & $0.3142\pms{0.0022}$
& $0.4869\pms{0.0007}$ & $0.4039\pms{0.0009}$
& $0.1854\pms{0.0065}$ & $0.2737\pms{0.0047}$
& $0.0539\pms{0.0007}$ & $0.1296\pms{0.0013}$ \\

\textbf{CPSI-Warpformer}
& $0.3052\pms{0.0017}$ & $0.3618\pms{0.0022}$
& $0.2448\pms{0.0006}$ & $0.2972\pms{0.0004}$
& $0.4499\pms{0.0028}$ & $0.3947\pms{0.0014}$
& $0.1850\pms{0.0031}$ & $0.2734\pms{0.0030}$
& $0.0447\pms{0.0011}$ & $0.1229\pms{0.0020}$ \\

\lightmidrule

HyperIMTS
& $0.2996\pms{0.0003}$ & $0.3598\pms{0.0002}$
& $0.2174\pms{0.0009}$ & $0.2837\pms{0.0007}$
& $0.3961\pms{0.0168}$ & $0.3720\pms{0.0114}$
& $0.1977\pms{0.0452}$ & $0.2733\pms{0.0082}$
& $0.0415\pms{0.0003}$ & $0.1144\pms{0.0009}$ \\

\textbf{CPSI-HyperIMTS}
& $0.2978\pms{0.0008}$ & $0.3570\pms{0.0007}$
& $0.2106\pms{0.0015}$ & $0.2782\pms{0.0010}$
& $0.3876\pms{0.0035}$ & $0.3658\pms{0.0018}$
&  $0.1970\pms{0.0312}$ & $0.2723\pms{0.0070}$ & $0.0415\pms{0.0002}$ & $0.1142\pms{0.0004}$ \\

\bottomrule
\end{tabular}
\caption{\textbf{CPI-CPSI comparison} between models with unrestricted cross-channel interactions CPI and their selective-interaction CPSI counterparts across five datasets.}
\label{tab:cpi_cpsi_comparison}
\end{table}

\noindent\textbf{Density-matched controls.}
To test if CPSI's improvements stem from its selection criterion rather than from reducing interaction density alone, we compare it with three masks that retain the same number of directed interactions: random sources with matched target in-degree (RS), random channel pairs (RP), and the top-ranked lagged-correlation pairs without bootstrap filtering (TK). As shown in \cref{tab:cpsi_controls}, CPSI achieves the lowest MSE in all six settings, and its advantage over TK indicates that bootstrap-based reliability filtering contributes beyond correlation ranking. The effect of sparsification itself is model-dependent: for Warpformer, density-matched random masks already recover much of the gain over dense interactions, whereas for CouplingFlow they underperform the dense model.

\begin{table}[H]
\centering
\scriptsize
\setlength{\tabcolsep}{5pt}
\renewcommand{\arraystretch}{1.1}
\begin{tabular}{llccccc}
\toprule
\textbf{Model} & \textbf{Dataset} & \textbf{Dense (CPI)} & \textbf{RS} & \textbf{RP} & \textbf{TK} & \textbf{CPSI} \\
\midrule
\textbf{CouplingFlow} & MIMIC-III & 0.4324 & 0.4447 & 0.4468 & 0.4469 & \textbf{0.4230} \\
                      & MIMIC-IV  & 0.2279 & 0.2334 & 0.2306 & 0.2320 & \textbf{0.2246} \\
\lightmidrule
\textbf{Warpformer}   & MIMIC-III & 0.4869 & 0.4549 & 0.4577 & 0.4547 & \textbf{0.4499} \\
                      & MIMIC-IV  & 0.2742 & 0.2544 & 0.2512 & 0.2511 & \textbf{0.2448} \\
\lightmidrule
\textbf{HyperIMTS}    & MIMIC-III & 0.3961 & 0.3999 & 0.3983 & 0.3971 & \textbf{0.3876} \\
                      & MIMIC-IV  & 0.2174 & 0.2160 & 0.2154 & 0.2147 & \textbf{0.2106} \\
\bottomrule
\end{tabular}
\caption{CPSI versus density-matched control masks (test MSE, mean over five seeds). RS: random sources with matched target in-degree; RP: random pairs; TK: top lagged-correlation pairs without bootstrap filtering. All masked variants retain the same number of directed interactions as CPSI.}
\label{tab:cpsi_controls}
\end{table}

\section{When Does Channel Partitioning Help?}
To characterize the conditions under which CPNI is most beneficial, we relate the mean CS$\rightarrow$CPNI MSE reduction across the four backbone pairs (\cref{tab:pairwise_cp_vs_cs}) to the number of channels per sample, $C/N$, where $C$ is the number of channels and $N$ the number of samples (\cref{tab:dataset_statistics}). As shown in \cref{tab:gain_vs_cn}, the MSE reduction tracks $C/N$ (Spearman $\rho = 0.87$), suggesting that partitioning helps most when data are limited relative to the number of channels. With only five datasets, however, this trend should be interpreted as indicative rather than conclusive.

\begin{table}[H]
\centering
\footnotesize
\setlength{\tabcolsep}{8pt}
\renewcommand{\arraystretch}{1.1}
\begin{tabular}{lcc}
\toprule
\textbf{Dataset} & $\bm{C/N}$ \textbf{($\times10^{-3}$)} & \textbf{Mean MSE reduction (\%)} \\
\midrule
\textbf{Activity}  & 8.8 & 39 \\
\textbf{MIMIC-IV}  & 5.6 & 43 \\
\textbf{MIMIC-III} & 4.5 & 20 \\
\textbf{USHCN}     & 4.5 & 18 \\
\textbf{Physionet} & 3.0 & 14 \\
\bottomrule
\end{tabular}
\caption{Mean CS$\rightarrow$CPNI MSE reduction across the four backbone pairs versus channels per sample ($C$ channels, $N$ samples).}
\label{tab:gain_vs_cn}
\end{table}

\section{Computational Cost}
\Cref{tab:runtime_memory} reports the time per batch and peak GPU memory of the CS, CPNI, CPI, and CPSI variants of the two strongest base models, measured with a batch size of 32 on the same GPU. Runtime is comparable across all variants, while peak memory increases moderately with channel partitioning and cross-channel interactions. CPSI applies a binary mask to dense attention and therefore targets generalization rather than computational savings; its runtime and memory match those of the corresponding CPI model. The mask itself is extracted once, offline, before training (see the CPSI section above).

\begin{table}[H]
\centering
\scriptsize
\setlength{\tabcolsep}{6pt}
\renewcommand{\arraystretch}{1.1}
\begin{tabular}{lcccc}
\toprule
\multirow{2}{*}{\textbf{Models}}
& \multicolumn{2}{c}{\textbf{Physionet}}
& \multicolumn{2}{c}{\textbf{MIMIC-III}} \\
\cmidrule(lr){2-3}\cmidrule(lr){4-5}
& \textbf{Time (ms)} & \textbf{Memory (GiB)}
& \textbf{Time (ms)} & \textbf{Memory (GiB)} \\
\midrule
\textbf{GRUwE}             & 71.6  & 0.12 & 79.9  & 0.54 \\
\textbf{CPNI-GRUwE}        & 70.2  & 0.13 & 80.1  & 0.65 \\
\textbf{CPI-GRUwE}         & 70.2  & 0.19 & 79.9  & 0.71 \\
\textbf{CPSI-GRUwE}        & 70.5  & 0.22 & 80.0  & 0.70 \\
\lightmidrule
\textbf{CouplingFlow}      & 120.1 & 0.11 & 139.2 & 0.55 \\
\textbf{CPNI-CouplingFlow} & 121.4 & 0.11 & 139.1 & 0.61 \\
\textbf{CPI-CouplingFlow}  & 124.8 & 0.21 & 142.3 & 0.61 \\
\textbf{CPSI-CouplingFlow} & 124.9 & 0.21 & 141.4 & 0.61 \\
\bottomrule
\end{tabular}
\caption{Time per batch and peak GPU memory (batch size 32, same GPU) for CS, CPNI, CPI, and CPSI variants of GRUwE and CouplingFlow.}
\label{tab:runtime_memory}
\end{table}

\section{Hyperparameter Tuning}
We perform model-specific hyperparameter tuning using the search spaces reported in Table~\ref{tab:hyperparameter_search}. Here, $d_{\mathrm{model}}$ denotes the hidden representation size, $L$ denotes the number of model layers, and the number of attention heads controls the number of parallel attention operations. The remaining hyperparameters are architecture-specific: the number of flow layers and the recognition dimensions determine the capacity of CouplingFlow; and the number of reference points govern mTAND's continuous-time attention mechanism. For each model and dataset, we select the configuration achieving the lowest validation loss.

\begin{table}[H]
\centering
\scriptsize
\resizebox{\columnwidth}{!}{
\begin{tabular}{lp{10.5cm}}
\toprule
\textbf{Model} & \textbf{Hyperparameter search space} \\
\midrule
\textbf{GRU} &
$d_{\mathrm{model}}\in\{32,64,128,256,512\}$; $L\in\{1,2,4,8\}$ \\

\textbf{GRUwE} &
$d_{\mathrm{model}}\in\{32,64,128,256,512\}$;
$L\in\{1,2,4\}$\\

\textbf{CouplingFlow} &
$d_{\mathrm{model}}\in\{25, 50, 100, 200\}$;
flow layers $\in\{1,2,4\}$;
recognition dimension $\in\{20,40\}$ \\

\textbf{mTAND} &
$d_{\mathrm{model}}\in\{32,64,128,256,512\}$;
attention heads $\in\{1,4,8\}$;
reference points $\in\{8,32,64,128\}$ \\

\textbf{GraFITi} &
$d_{\mathrm{model}}\in\{32,64,128,256,512\}$;
$L\in\{1,2,4\}$;
attention heads $\in\{1,4,8\}$ \\

\textbf{HyperIMTS} &
$d_{\mathrm{model}}\in\{32,64,128,256,512\}$;
$L\in\{1,2,4\}$;
attention heads $\in\{1,4,8\}$ \\
\bottomrule
\end{tabular}}
\caption{Model-specific hyperparameter grid search parameter values.}
\label{tab:hyperparameter_search}

\end{table}

\textbf{Parameter-matching protocol.} For CS--CPNI pairs, we additionally adjust the hidden dimension $H$ and the number of layers $L$ of the CS model during tuning so that its total number of trainable parameters is comparable to that of its CPNI counterpart. \Cref{tab:param_matching} reports the resulting configurations.

\begin{table}[H]
\centering
\scriptsize
\setlength{\tabcolsep}{4pt}
\renewcommand{\arraystretch}{1.1}
\begin{tabular}{lcccccc}
\toprule
\multirow{2}{*}{\textbf{Model}}
& \multicolumn{2}{c}{\textbf{USHCN}}
& \multicolumn{2}{c}{\textbf{Physionet}}
& \multicolumn{2}{c}{\textbf{MIMIC-IV}} \\
\cmidrule(lr){2-3}\cmidrule(lr){4-5}\cmidrule(lr){6-7}
& \textbf{CS} & \textbf{CPNI} & \textbf{CS} & \textbf{CPNI} & \textbf{CS} & \textbf{CPNI} \\
\midrule
\textbf{GRU}          & 64/1/14.0  & 16/2/16.2 & 128/1/68.4  & 16/1/58.8  & 256/2/695.4 & 32/1/633.7 \\
\textbf{GRUwE}        & 32/2/25.6  & 16/2/24.2 & 128/4/817.0 & 32/2/680.9 & 128/4/866.4 & 16/2/484.9 \\
\textbf{CouplingFlow} & 25/1/24.0  & 16/2/18.8 & 100/4/263.3 & 32/2/358.3 & 200/2/444.6 & 16/2/376.1 \\
\textbf{mTAND}        & 32/1/44.2  & 4/1/31.4  & 128/1/516.4 & 8/1/390.5  & 128/1/809.4 & 8/1/894.3 \\
\bottomrule
\end{tabular}
\caption{Configurations of parameter-matched CS--CPNI pairs, reported as hidden dimension $H$ / number of layers $L$ / total trainable parameters (thousands).}
\label{tab:param_matching}
\end{table}

\section{Simple Baselines}
For reference, we report two simple per-channel predictors: the last observed value of each channel and the mean of each channel over the context window. \Cref{tab:simple_baselines} reports their MSE.

\begin{table}[H]
\centering
\footnotesize
\setlength{\tabcolsep}{8pt}
\renewcommand{\arraystretch}{1.1}
\begin{tabular}{lccc}
\toprule
\textbf{Baseline} & \textbf{USHCN} & \textbf{Physionet} & \textbf{MIMIC-III} \\
\midrule
\textbf{Last observed value} & 0.737 & 0.408 & 0.587 \\
\textbf{Context mean}        & 0.591 & 0.422 & 0.689 \\
\bottomrule
\end{tabular}
\caption{Test MSE for simple baselines.}
\label{tab:simple_baselines}
\end{table}
\section{Computing Infrastructure}
We used one server machine to deploy the experiments reported in the paper. This machine is equipped with 100 GB memory, one NVIDIA L40S GPU, with Intel Xeon Platinum 8462Y+ @ 2.80 GHz processor and 16 CPU cores.

\end{document}